\documentclass[letterpaper]{article} 
\usepackage{aaai2027}  
\usepackage[hyphens]{url}  
\usepackage{graphicx} 
\usepackage{natbib}  
\usepackage{caption} 
\usepackage{algorithm}
\usepackage{algorithmic}

\usepackage{newfloat}
\usepackage{listings}
\DeclareCaptionStyle{ruled}{labelfont=normalfont,labelsep=colon,strut=off} 
\floatstyle{ruled}
\newfloat{listing}{tb}{lst}{}
\floatname{listing}{Listing}

\usepackage{algorithm}
\usepackage{algorithmic}
\usepackage{multirow}
\usepackage{amsmath}
\usepackage{cleveref}
\usepackage{graphicx}
\usepackage{subcaption}
\usepackage{diagbox}
\usepackage[table]{xcolor}
\usepackage{booktabs}
\usepackage{makecell}
\usepackage{amssymb}
\usepackage{amsfonts}
\usepackage{newfloat}
\usepackage{listings}

\title{SpatialStream: Internal Structure-Guided Adaptive Spatial Injection for Vision-Language Models}

\author{Wanying Wang$^{1,2}$, Zeyu Ma$^{1}$, Yangchun Zhang$^{2}$, Mingang Chen$^{1}$\corresponding, Yaxin Peng$^{2}$\corresponding }
\affiliations{$^{1}$ Shanghai Key Laboratory of Computer Software Evaluating and Testing,\\ Shanghai Development Center of Computer Software Technology\\
$^{2}$ Shanghai University}

\begin{document}

\maketitle

\begin{abstract}
Large Vision-Language Models (VLMs) have achieved remarkable progress in multimodal understanding, yet they still struggle with spatial reasoning. Recent efforts primarily enhance spatial capabilities by empirically integrating representations from 3D foundation models through external fusion or manually selected layer injection. However, these approaches overlook the internal structures of both VLMs and 3D foundation models, which determine where spatial information is needed and what geometric representations should be injected. Inspired by the two-stream hypothesis of human visual processing, we investigate the intrinsic differences in the internal processing of visual-semantic and spatial reasoning tasks in VLMs. 
Through attention analysis and representation interventions, we identify a fundamental structural deficiency: current VLMs lack a stable internal pathway for spatial processing. Motivated by this finding, we propose SpatialStream, an internal structure-guided adaptive spatial injection framework for VLMs. 
Specifically, we first localize spatial-demand structures within VLMs using a gradient-informed structured importance metric, and verify these structures correspond to unstable regions for spatial processing through topological consistency analysis. 
We then identify multi-level representations in 3D foundation models that are topologically stable and geometrically informative.
Accordingly, SpatialStream performs targeted injection of the identified geometric representations into the localized spatially deficient regions within VLMs, thereby establishing an internal spatial processing pathway for enhanced spatial reasoning.
Extensive experiments demonstrate that SpatialStream substantially improves the spatial reasoning capabilities of VLMs while preserving their general multimodal performance. Our findings highlight internal model structures as a promising avenue for advancing spatial intelligence in VLMs.

\end{abstract}
 
\section{Introduction}
Spatial reasoning is a fundamental capability for multimodal models to understand physical space, serving as a key step toward spatial intelligence that enables perception and interaction with the complex real world~\cite{zhang2025_spar,yang2025_thinking_space}.
Despite the remarkable progress of large Vision-Language Models (VLMs) in general multimodal understanding~\cite{li2023blip2}, existing VLMs still exhibit substantial limitations on spatial reasoning tasks. They struggle with 3D spatial relations, viewpoint transformation, distance estimation, and temporal object correspondence~\cite{yang2025_thinking_space,zhang2025_spar,yin2025_spatial_mental_modeling}.

\begin{figure}[t]
  \centering
  \includegraphics[width=\linewidth]{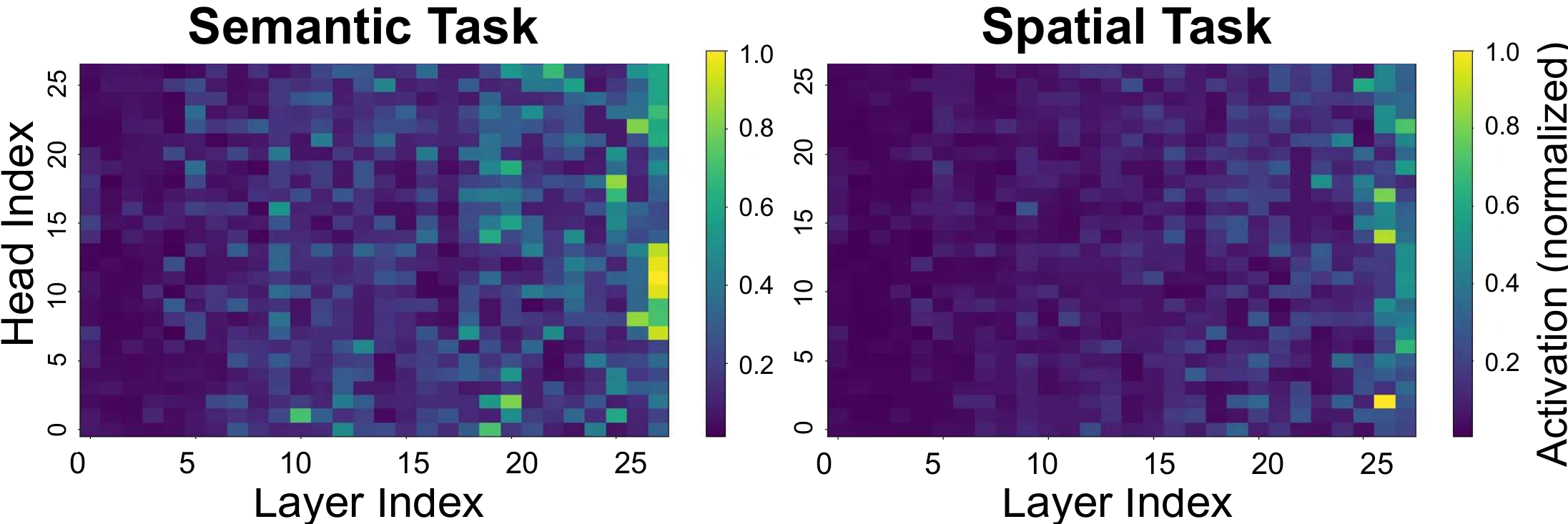}
  \caption{Attention activation maps of Qwen2.5-VL-3B over spatial and semantic tasks. Attention stay weak under spatial task and activated concentrated in final layers, while the semantic task shows broader internal activations.}
  \label{fig:attention}
\end{figure}

\begin{figure}[t]
    \centering
    \includegraphics[width=\linewidth]{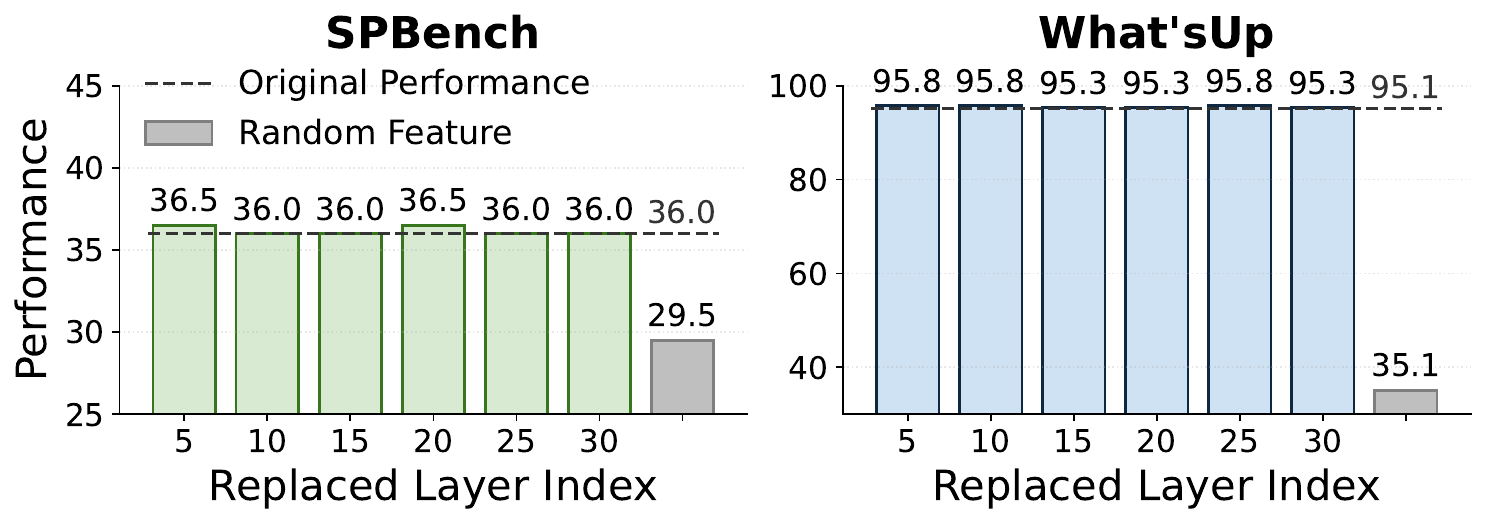}
    \caption{Representation intervention on spatial-task patch tokens. Replacing them with paired semantic-task representations preserves spatial performance, while replace with random feature causes a clear drop. 
}
\label{fig:tokenreplace}
\end{figure}

Why do VLMs remain fragile in spatial reasoning and far below human-level performance? The two-stream hypothesis of human visual cognition, which posits that a ``ventral stream'' supports object semantic recognition and a ``dorsal stream'' contributes to spatial location~\cite{mishkin1983object,ungerleider1994what_where}, motivates us to examine the internal processing patterns of VLMs when they are confronted with visual-semantic and spatial reasoning tasks.
To this end, we construct paired semantic–spatial that share same image inputs and differ only in the queried task, then looking into their internal visual attention. As shown in Fig. \ref{fig:attention}, compared with semantic tasks, patch tokens under spatial queries are weakly activated across most layers, with broad activation emerging only in late layers. Further, we conduct layer representation interventions by replacing spatial-task patch-token representations with their semantic-task counterparts. Interestingly, Fig. \ref{fig:tokenreplace} shows that spatial reasoning performance is not impaired and even improves. Together, these observations suggest that spatial decisions in VLMs are largely dominated by semantic-oriented visual representations rather than supported by a stable internal spatial processing pathway. This finding reveals an internal structural deficiency underlying spatial reasoning failures and 
highlights the need to construct an internal spatial processing pathway within VLMs.

Building on this observation, it requires identify where spatial compensation is needed and introduce appropriate spatial information in a targeted manner to build a spatial processing pathway. This naturally leads to two fundamental questions: where should spatial information be injected, and what spatial information should be injected? With the development of 3D foundation models, recent studies have explored incorporating their geometric priors into VLMs to improve spatial reasoning~\cite{wang2025vggt,wang2026pi3}. For example, VG-LLM and Spatial-MLLM perform input-side fusion by concatenating VGGT-derived 3D geometry output tokens with visual patch tokens and feeding the fused token sequence into VLMs~\cite{zheng2025_learning_from_videos,wu2025_spatialmllm_boosting_mllm}. 3DRS and 3DThinker focus on the output side by aligning VLM output tokens with VGGT predictions~\cite{huang2025_3drs_mllms_need,chen2025_think_geometric_imagination}. SpatialStack further considers intermediate representations, injecting the VGGT feature layers used for dense prediction into the first three layers of the VLM~\cite{zhang2026_spatialstack_layered_geometrylanguage}. 
However, these methods remain constrained by empirical input/output-level fusion or manually specified layer injection. They are agnostic to where VLMs require spatial compensation and do not adequately consider which geometric representations should be selected for injection, leaving adaptive, internal structure-guided spatial injection largely underexplored.

To address this limitation, we propose \textbf{SpatialStream}, an internal structure-guided spatial injection framework for VLMs. SpatialStream jointly analyzes the internal representations of VLMs and 3D foundation models to localize spatially deficient regions in the former and identify stable, information-rich geometric representations in the latter. Specifically, we first combine a block-wise structured importance criterion with topological persistence analysis with to determine which internal regions of the VLM require geometric enhancement. We then analyze the hierarchical representations of a 3D foundation model using topological persistence and effective rank measurements, identifying multi-layer features that exhibit both structural stability and high geometric informativeness. 
Finally, SpatialStream injects these representations into the identified VLM regions through a structured fusion mechanism that models the layer-wise evolution of geometric information. 
Extensive experiments across multiple benchmarks demonstrate that SpatialStream substantially improves 3D spatial reasoning while preserving general multimodal capabilities.
Our contributions are summarized as follows:
\begin{itemize}
\item We identify the absence of stable spatial processing pathway as a structural deficiency underlying VLM spatial reasoning failures, and develop an internal structure analysis protocol to locate spatially deficient VLM regions and geometric stable layers in 3D foundation models.
\item We propose SpatialStream, an internal structure-guided spatial injection framework for VLMs. By jointly analyzing the internal representations of VLMs and 3D foundation models, SpatialStream designs a structured fusion strategy guided by spatial demand and geometric informativeness, enabling adaptive, structured, and targeted enhancement of spatially deficient regions within VLMs.
\item Extensive experiments and ablation studies across multiple benchmarks demonstrate that SpatialStream significantly improves 3D spatial reasoning while preserving general multimodal capabilities, validating the effectiveness of internal structure-guided geometric injection.
\end{itemize}

\section{Related Work}

\noindent \textbf{Spatial Reasoning in VLMs.}
Recent spatial reasoning benchmarks, including CV-Bench, SPBench, SPAR-Bench, MindCube, and VSI-Bench, reveal substantial VLM limitations in 3D spatial relations, viewpoint transformation, distance estimation, and spatial mental modeling~\cite{tong2024cambrian1,li2025_spatialladder,zhang2025_spar,yin2025_spatial_mental_modeling,yang2025_thinking_space}.
To improve spatial reasoning, prior work explicitly introduces 3D data into VLMs. PointLLM and 3D-LLM take point-cloud features as inputs~\cite{xu2024_pointllm,hong2023_3dllm}, while LLaVA-3D and Video-3D LLM back-project 3D coordinates from depth maps and camera parameters to provide spatial context~\cite{zhu2025_llava3d,zheng2025_video3dllm}. These methods offer direct geometric information, but typically rely on high-quality 3D annotations, depth estimation, or camera parameters~\cite{xu2024_pointllm,hong2023_3dllm,zhu2025_llava3d}. To reduce the dependence on costly 3D annotations, recent works fine-tune VLMs with spatial question-answering data from 2D images or videos. SpatialVLM, SpaceQwen, SpatialLadder, Cambrian-S, and SPAR construct large-scale spatial instruction data to enhance spatial reasoning capability~\cite{chen2024_spatialvlm,remyxai2025_spaceqwen,li2025_spatialladder,yang2025_cambrians,zhang2025_spar}. Although proven effective, these methods mainly learn geometric structures indirectly from 2D observations and textual annotations~\cite{chen2024_spatialvlm,remyxai2025_spaceqwen}.
With the development of 3D foundation models, recent efforts begin to exploit the geometric representations learned by these models to efficiently provide spatial priors for VLMs~\cite{wang2025vggt,wang2026pi3,wu2025_spatialmllm_boosting_mllm,fan2025_vlm3r_visionlanguage_models}.

\noindent \textbf{Incorporating 3D Foundation Models into VLMs.}
Recently, 3D foundation models such as VGGT and $\pi^3$ have demonstrated strong geometric perception, performing multi-view correspondence, camera pose estimation, depth prediction, and point-cloud reconstruction within a unified Transformer architecture~\cite{wang2025vggt,wang2026pi3}. They encode rich spatial structures, providing a new basis for enhancing the 3D perception and spatial reasoning capabilities of VLMs~\cite{wang2025vggt,wang2026pi3}.
Existing works have explored different ways of integrating geometric representations from 3D foundation models into VLMs. One line of work focuses on input-level fusion: VG-LLM, Spatial-MLLM, and VLM-3R \cite{fan2025_vlm3r_visionlanguage_models} introduce the outputs of VGGT or CUT3R into input visual patch tokens to enhance the 3D perception of VLMs~\cite{zheng2025_learning_from_videos,wu2025_spatialmllm_boosting_mllm}.
In parallel, 3DRS and 3DThinker perform geometric alignment on the output side, aligning patch tokens or latent tokens with VGGT outputs. Further, some works investigate intermediate-layer injection. SpatialStack \cite{zhang2026_spatialstack_layered_geometrylanguage} injects the VGGT feature layers used for dense prediction into the first three layers of the VLM. GeoThinker injects the final-layer geometry features into a fixed contiguous 75\% of VLM layers. G$^{2}$VLM \cite{hu2025_g2vlm_geometry_grounded} adopts a Mixture-of-Transformers (MoT) to fuse information from geometric and semantic experts.
However, these methods rely on input-level fusion, output-level alignment, or manually specified layer injection. On the one hand, they lack an internal exploration to VLMs, making it unclear where the model require geometric information injection. On the other hand, they typically use the final or manually selected layers of 3D foundation models, without principled guidance of the geometry information to be injected.
To address this limitation, we propose SpatialStream, which is guided by the internal structures of both VLMs and 3D foundation models, adaptively localizes spatially deficient regions in VLMs and geometrically informative stable regions in 3D foundation models, and injects representations from the latter into the former to achieve structure-guided spatial reasoning enhancement.

\section{VLMs Lack a Spatial Processing Stream}
\label{sec:3.1}
To investigate the source of fragile spatial reasoning, we look inside the model and examine how VLMs internally process semantic and spatial tasks. Specifically, we construct paired semantic-spatial tasks that share identical visual inputs and differ only in the queried task type. We sample 200 examples each from two spatial reasoning benchmarks, SPBench \cite{li2025_spatialladder} and What'sUp \cite{kamath2023whatsup}, whose questions take the form ``What is the spatial position of object A relative to object B?'' For every sampled image, we construct a semantic counterpart by reformulating the question as ``What objects are present in the image?''.

We first examine the internal visual attention maps of Qwen2.5-VL-3B. As shown in Fig. \ref{fig:attention}, under semantic queries, patch token activations rise from the middle layers and remain high through the deep layers, indicating that visual-semantic information is progressively attended to and integrated across a substantial portion of the model. In contrast, activations under spatial queries stay weak across most layers and become broadly activated only near the output layers. Since the late layers of VLMs are typically associated with language integration and response formation \cite{valeriani2023geometry,lad2406remarkable}, this pattern suggests that VLMs may not develop a stable internal pathway for spatial processing, but instead attempt to resolve spatial queries at a late stage through semantically biased representations.
To further validate this hypothesis, we perform a representation intervention: for a given spatial-task input, we replace the patch token representations at a chosen layer with its paired semantic-task counterpart, and measure the resulting change in spatial-task performance. 
If VLMs possessed a dedicated spatial processing pathway, such replacement should disrupt that pathway and degrade spatial performance. Interestingly, as Fig. \ref{fig:tokenreplace} shows, while replacing patch representations with random ones severely degrades performance, replacing them with semantic-task counterparts does not reduce performance and even leads to improvement at several layers. This intervention result indicates that spatial reasoning in current VLMs is not supported by a stable spatial processing pathway, but instead largely relies on semantic-oriented visual priors.
This motivates us to localize where such spatial deficiencies arise inside VLMs and to introduce appropriate geometric information into these regions, enabling targeted enhancement of spatial reasoning.

\begin{figure*}[t]
     \centering
    \includegraphics[width=\linewidth]{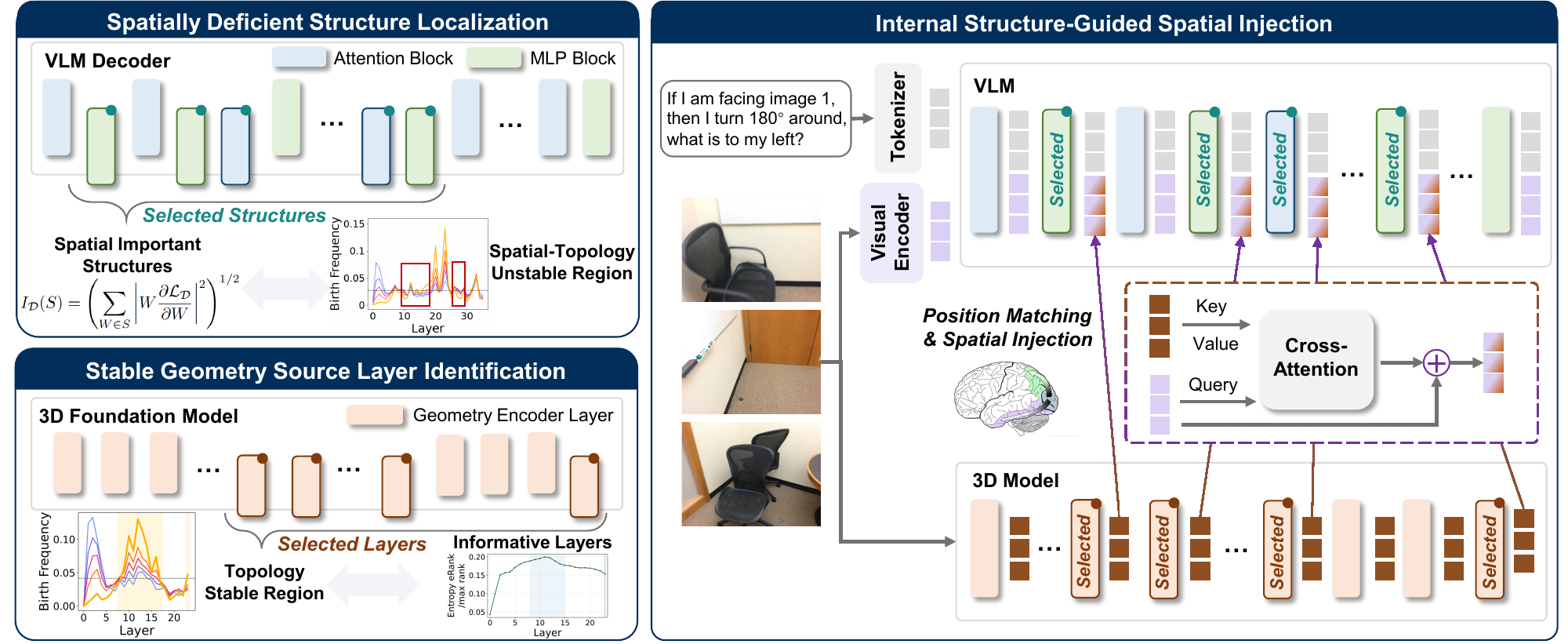}
    \caption{Framework of SpatialStream. SpatialStream provides an internal structure-guided spatial injection method for VLMs. It localizes spatially deficient VLM blocks using gradient-informed metric and topological analysis, while identifying stable and rich geometric representations in the 3D foundation model through topology and rank analysis. The selected 3D representations are then injected into the deficient VLM regions, forming an internal spatial stream for improved spatial reasoning.}
    \label{fig:framework}   
\end{figure*}

\begin{figure}[t]
    \centering

    \begin{minipage}{0.495\linewidth}
        \centering
        \includegraphics[width=\linewidth]{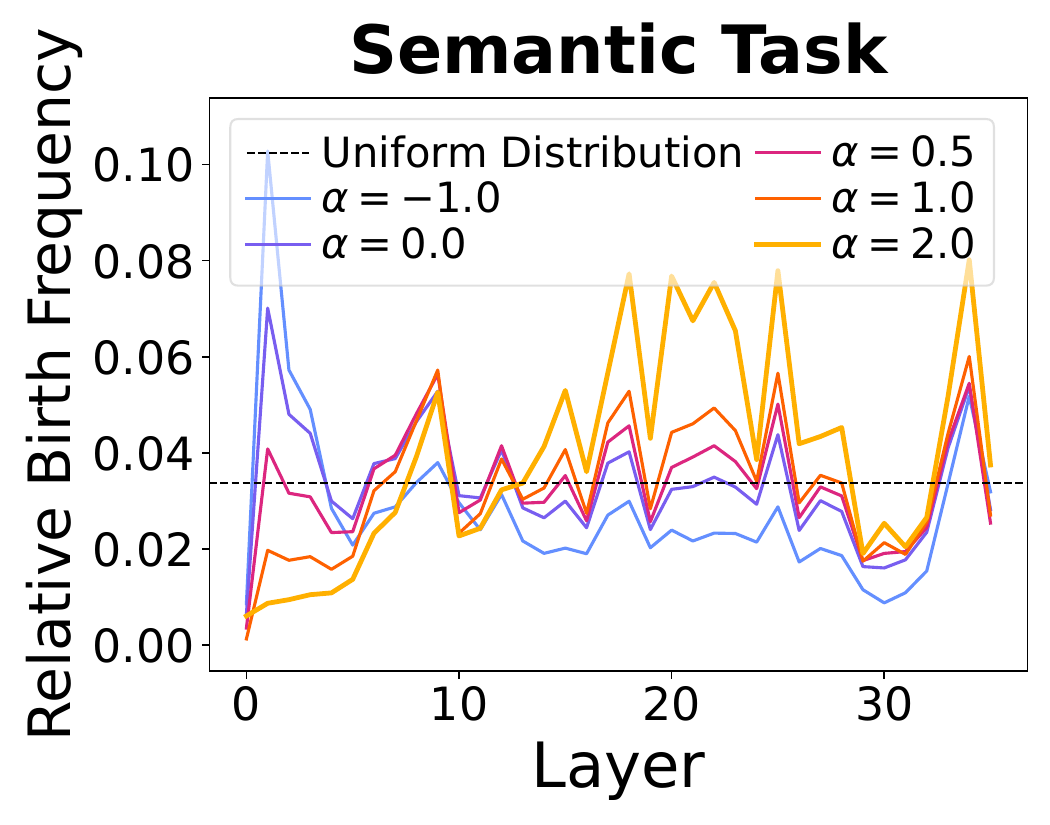}
    \end{minipage}
    \hfill
    \begin{minipage}{0.495\linewidth}
        \centering
        \includegraphics[width=\linewidth]{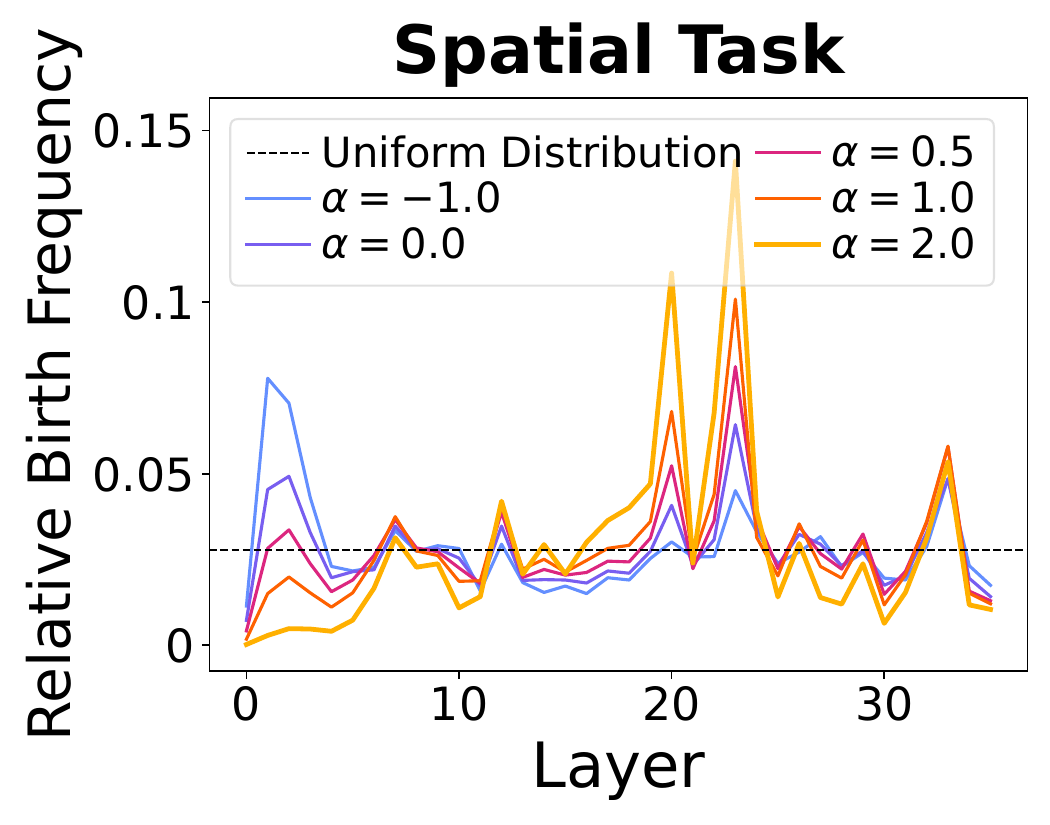}
    \end{minipage}

    \caption{Topological persistence comparison. General semantic tasks exhibit stable and high birth frequency of long-lived structures in the middle layers, whereas spatial tasks produce only in a few late layers.
    }
    \label{fig:freq}
    \vspace{-10pt}
\end{figure}

\begin{figure}[t]
    \centering

    \begin{subfigure}[b]{\linewidth}
        \centering
        \includegraphics[width=\linewidth]
        {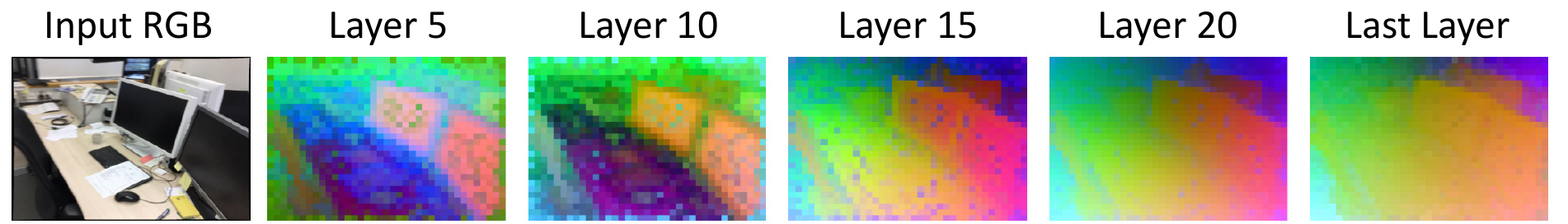}
        \caption{PCA visualization across VGGT layers}
        \label{fig:pca}
    \end{subfigure}

    \par\medskip

    \begin{subfigure}[t]{0.49\linewidth}
        \centering
        \includegraphics[width=\linewidth]{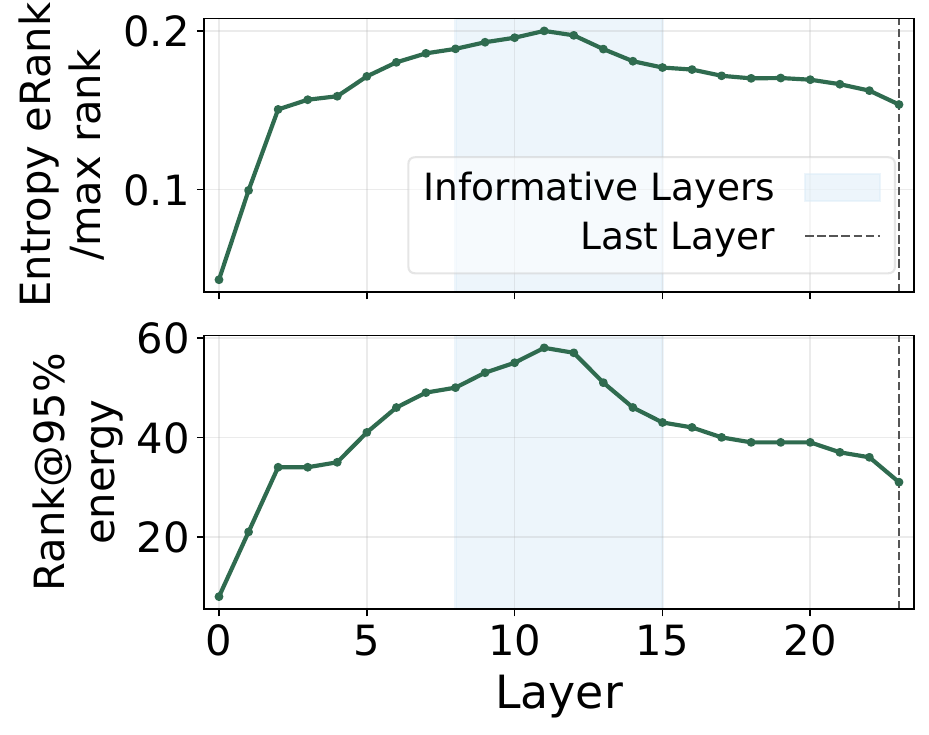}
        \caption{Layer-wise rank}
        \label{fig:rank}
    \end{subfigure}%
    \hfill
    \begin{subfigure}[t]{0.49\linewidth}
        \centering
        \includegraphics[width=\linewidth]
        {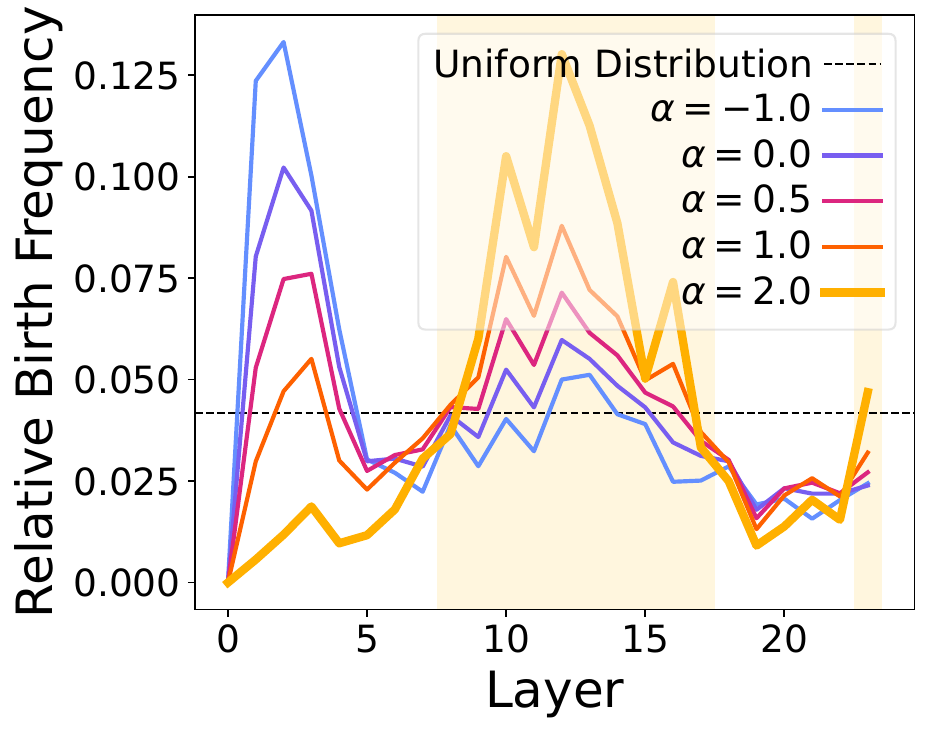}
        \caption{Topological persistence}
        \label{fig:persistence}
    \end{subfigure}

    \caption{Analysis of VGGT representations.
    (a) PCA visualization.
    (b) Layer-wise rank indicates middle layers
    preserve rich representations.
    (c) Topological persistence reveals stable geometric
    representations in layers 8--17 and layer 23.}
    \label{fig:vggtrank}
    \vspace{-10pt}
\end{figure}

\subsection{Spatial Deficiency Localization in VLMs}
Inspired by structured pruning, which shows that gradient-based criteria can serve as a fine-grained estimate of internal structure importance to model performance~\cite{ma2023llmpruner,zhang-etal-2024-loraprune}, we adopt such criteria as a diagnostic signal to localize the spatial processing demand within VLMs.
Let $\mathbb{S}$ denote the set of attention and MLP block in the language backbone of a VLM. Given a dataset $\mathcal{D}$, we estimate the gradient information of $S\in\mathbb{S}$ as
\begin{equation}
I_{\mathcal{D}}(S)=
\left(
\sum_{W\in S}
\left|
W\frac{\partial \mathcal{L}_{\mathcal{D}}}{\partial W}
\right|^2
\right)^{1/2},
\label{eq:structure_taylor_importance}
\end{equation}
where $\mathcal{L}_{\mathcal{D}}$ is the supervised loss on $\mathcal{D}$ and $W$ denotes a parameter inside structure $S$.
We compute Eq.~\ref{eq:structure_taylor_importance} on spatial reasoning dataset $\mathcal{D}_{\rm spa}$ and general visual dataset $\mathcal{D}_{\rm vis}$, then spatial-demanded structures then can be obtained by excluding semantic-important structures from spatial ones:
\begin{equation}
S_{\rm spa}=
\operatorname{TopK}_{S\in\mathbb{S}} I_{\mathcal{D}_{\rm spa}}(S)
\setminus
\operatorname{TopK}_{S\in\mathbb{S}} I_{\mathcal{D}_{\rm vis}}(S).
\label{eq:spatial_demanded_structure}
\end{equation}
In this way, we localize the internal structures $S_{\rm spa}$ that are required by spatial reasoning that not merely shared by generic visual semantics. In practice, we select the highest-scoring 25\% of blocks as the spatial-demand structures. Detailed block information is in Supplementary Material.
To further verify that the spatial-demand structures $S_{\rm spa}$ identified by the pruning-based metric correspond to spatially deficient regions, we analyze the topological consistency of model representations.
Prior work has shown that zigzag persistence can track the evolution of internal representations and provide interpretable descriptors of processing phases and representation stability in large models \cite{topological}.
For each task mode $t\in\{\mathrm{spatial},\mathrm{semantic}\}$, we extract the last-token representation at every layer $l \in L$ and form a layer-wise point cloud
$
X_\ell^t.
$
We construct a KNN graph over each $\mathbf{X}_\ell^t$, lift it to a clique complex $K_\ell^t$, and connect adjacent layers through intersection complexes:
\begin{equation}
K_1^t \hookleftarrow K_1^t\cap K_2^t \hookrightarrow K_2^t
\hookleftarrow \cdots \hookrightarrow K_L^t .
\label{eq:zigzag_filtration}
\end{equation}
The resulting zigzag persistence diagram contains birth-death pairs $(b,d)$ for $p$-dimensional topological structures, with lifetime $\tau=d-b$.
Short-lived structures indicate rapid rearrangement of relative sample geometry between nearby layers, whereas long-lived structures indicate relations that remain stable across multiple layers. The birth relative frequency summarizes where such structures are born:
\begin{equation}
B_{p,\alpha}^{t}(\ell)=
\frac{\widetilde{B}_{p,\alpha}^{t}(\ell)}
{\sum_{\ell'}\widetilde{B}_{p,\alpha}^{t}(\ell')},
~
\widetilde{B}_{p,\alpha}^{t}(\ell)=
\frac{\sum_d |d-\ell|^\alpha \mathrm{PI}_{p}^{t}(\ell,d)}
{\sum_d |d-\ell|^\alpha},
\label{eq:birth_relative_frequency}
\end{equation}
where $\mathrm{PI}_{p}^{t}(\ell,d)$ counts $p$-dimensional structures born at layer $\ell$ and dying at layer $d$.
When $\alpha<0$, it emphasizes short-lived structures, while $\alpha>0$ emphasizes long-lived structures.

As shown in Fig. \ref{fig:freq}, we observe a clear difference between semantic and spatial processing.
For semantic tasks, long-lived topological structures are born broadly and smoothly around middle layers, whereas spatial tasks show sparse long-lived structures concentrated in late few layers, indicating unstable spatial processing within the model.
More importantly, the spatial-demanded region identified by Eq.~\ref{eq:spatial_demanded_structure} align with regions where the long-lived spatial birth frequency is low, validating that $S_{\rm spa}$ are high-demand structures located where the model lacks stable spatial processing stream.
This localization provides principled structural guidance for compensating for such deficient regions.
We therefore use $S_{\rm spa}$ as the target structure for subsequent spatial injection.

\section{Building a Spatial Stream for VLMs}
With the localized spatially deficient structures, the next step is to identify appropriate geometric information from a 3D foundation model and integrate it into these regions. This section first analyzes geometry representations and then presents SpatialStream for structure-guided spatial injection.

\subsection{Extraction of Geometry Information from 3D Foundation Models}
For 3D foundation models, PCA visualization of VGGT in Fig. \ref{fig:vggtrank}(a) shows that middle-layer representations exhibit clearer structural separation and geometry-related variation, suggesting that these layers may preserve richer spatial information than merely using the final output representation.
To identify geometry features that are both stable and informative, we analyze the layer-wise representations through topological persistence and effective rank measurements.
Specifically, from each VGGT aggregator layer $\ell$, we extract the mean of register tokens and compute zigzag persistence together with birth relative frequency, following the same topological protocol as above.
As shown in Fig.~\ref{fig:vggtrank}(c), the birth relative frequency of long-lived topological structures reaches high values around layers 8-17 and layer 23, indicating stable geometry-processing stages in these regions.
We further measure the information richness of each layer using SVD-based effective rank metrics.
For layer $\ell$, we collect the register-mean features into a matrix $\mathbf{Z}_\ell\in\mathbb{R}^{N\times d}$ , center it column-wise, and compute its singular values $\{\sigma_{\ell,j}\}$.
We adopt the normalized entropy effective rank:
$
\mathrm{eRank}_{\rm norm}(\ell)=
\frac{
\exp\left(-\sum_j p_{\ell,j}\log p_{\ell,j}\right)
}{
\min(N-1,d)
}
$
where
$
p_{\ell,j}=\frac{\sigma_{\ell,j}}{\sum_j\sigma_{\ell,j}},
$
and Rank@95\% energy:
$
\mathrm{Rank}_{95}(\ell)=
\min\left\{r:
\frac{\sum_{j=1}^{r}\sigma_{\ell,j}^{2}}
{\sum_j\sigma_{\ell,j}^{2}}
\geq 0.95
\right\}.
$
Higher $\mathrm{eRank}_{\rm norm}$ and $\mathrm{Rank}_{95}$ indicate that the representation occupies more effective dimensions, reflecting richer internal geometry information.
As shown in Fig. \ref{fig:vggtrank}(b), the ranks also achieve high values in middle layers 8-17, verifying that the topologically stable layers also contain richer geometry information. 
Therefore, we select the VGGT representations from layers $\Omega_{\rm geo}=\{8,\ldots,17,23\}$ as the source for injection that provides stable and informative geometry representations.

\subsection{SpatialStream}

Given the spatial-deficient region $S_{\rm spa}$ in VLMs and the stable geometry source layers $\Omega_{\rm geo}$ in the 3D foundation model, we propose SpatialStream, as shown in Fig.~\ref{fig:framework}, to build an internal spatial stream through targeted geometry injection.
Specifically, we use a linear mapping $\pi$ to match the positions of VLM spatial-demanded structures with the positions of selected VGGT geometry layers. For a VLM structure $S_i$, $\pi(S_i)$ denotes the VGGT layer whose relative position is linearly aligned with that of $S_i$. In this way, each VLM structure receives geometry features from the VGGT layer at the corresponding depth.

Let $\mathbf{H}_i\in\mathbb{R}^{B\times N_p\times d_v}$ be the VLM image patch-token representation at structure $S_i$, and $\mathbf{G}_{\pi(S_i)}\in\mathbb{R}^{B\times N_g\times d_g}$ be the geometry token representation from the corresponding VGGT layer.
We first project them into a shared space:
\begin{equation}
\hat{\mathbf{H}}_i=P_v^i(\mathbf{H}_i),\quad
\hat{\mathbf{G}}_i=P_g^i(\mathbf{G}_{\pi(S_i)}),
\end{equation}
where $P_v^i(\cdot)$ and $P_g^i(\cdot)$ are learnable projections with aligned dimension $d_a$.
Then we use the VLM patch tokens as queries and the VGGT geometry tokens as keys and values to perform cross-attention:
\begin{equation}
\mathbf{A}_i =
\operatorname{softmax}
\left(
\frac{
(\mathbf{W}_q^i \hat{\mathbf{H}}_i)(\mathbf{W}_k^i \hat{\mathbf{G}}_i)^\top
}{
\sqrt{d_a}
}
\right)
\mathbf{W}_v^i \hat{\mathbf{G}}_i .
\end{equation}
The attended geometry representation is projected back to the VLM hidden space and integrated into the patch tokens through a residual update:
\begin{equation}
\Delta \mathbf{H}_i=P_o^i(\mathbf{A}_i),\quad
\mathbf{H}_i' = \mathbf{H}_i+\Delta \mathbf{H}_i .
\end{equation}

\section{Experiments}

\begin{table*}[t]
\centering
\small
\setlength{\tabcolsep}{5pt}
\renewcommand{\arraystretch}{1.08}
\resizebox{1\linewidth}{!}{
\begin{tabular}{l|cc|cc|cccc|c}
\toprule
\multirow{2}{*}{\textbf{Model}}
& \multicolumn{2}{c|}{\textbf{CV-Bench}}
& \multicolumn{2}{c|}{\textbf{SPBench}}
& \multirow{2}{*}{\textbf{SPAR-Bench}}
& \multirow{2}{*}{\textbf{MindCube}}
& \multirow{2}{*}{\textbf{VSI-Bench}}
& \multirow{2}{*}{\textbf{EmbSpatial}}
& \multirow{2}{*}{\textbf{Avg.}} \\
\cmidrule(lr){2-3} \cmidrule(lr){4-5}
& \textbf{2D}
& \textbf{3D}
& \textbf{SI}
& \textbf{MV}
&
&
&
&
& \\
\midrule

\rowcolor{blue!5}
\multicolumn{10}{l}{\textit{\textbf{Baseline}}} \\
Qwen2.5-VL-3B~\cite{bai2025qwen25vl}
& 66.5 & 71.8 & 25.3 & 20.0 & 30.1 & 33.2 & 28.5 & 62.3 & 41.0 \\
Qwen3.5-4B~\cite{qwen2026_qwen35}
& 78.9 & 85.2 & 50.6 & 55.9 & 31.5 & 38.5 & 53.6 & 77.1 & 56.0 \\

\rowcolor{blue!5}
\multicolumn{10}{l}{\textit{\textbf{Proprietary Models}}} \\
Human Level
& -- & -- & -- & -- & 67.3 & 94.5 & 79.2 & 90.3 & -- \\
GPT-4o~\cite{openai2024_gpt4o}
& 74.8 & 83.0 & 42.4 & 48.2 & 36.4 & 38.8 & 34.0 & 65.9 & 49.9 \\
Gemini-2.5-Pro~\cite{comanici2025_gemini25}
& 74.2 & 85.0 & 55.6 & 58.3 & 36.3 & 52.2 & 53.5
& 78.8 & 59.6 \\

\rowcolor{blue!5}
\multicolumn{10}{l}{\textit{\textbf{Open-source Models}}} \\
LLaVA-OneVision-7B~\cite{li2024_llavaonevision}
& 58.6 & 73.4 & 33.2 & 32.2 & 31.2 & 47.4 & 32.4 & 72.9 & 47.1 \\
InternVL3-8B~\cite{zhu2025_internvl3}
& 76.7 & 86.0 & 51.5 & 52.9 & 35.9 & 41.5 & 42.1 & 76.3 & 54.9 \\
Qwen2.5-VL-7B~\cite{bai2025qwen25vl}
& 70.4 & 74.3 & 38.1 & 33.8 & 34.9 & 34.7 & 34.7 & 71.8 & 47.4 \\

\rowcolor{blue!5}
\multicolumn{10}{l}{\textit{\textbf{Spatial Intelligence Models}}} \\
SpaceQwen2.5-VL-3B~\cite{remyxai2025_spaceqwen}
& 60.8 & 55.5 & 20.7 & 15.8 & 24.2 & 33.3 & 25.5 & 60.0 & 36.6 \\
SpatialLadder-3B~\cite{li2025_spatialladder}
& 72.4 & 74.9 & \textbf{70.2} & 70.9 & 34.4 & 46.8 & 45.7 & 58.2 & 54.9 \\
VG-LLM-4B~\cite{zheng2025_learning_from_videos}
& 71.3 & 87.7 & 45.8 & 61.8 & 60.4 & 36.9 & 47.3 & 64.2 & 57.0 \\
Spatial-MLLM-4B~\cite{wu2025_spatialmllm_boosting_mllm}
& 59.5 & 73.8 & 43.7 & 53.1 & 35.1 & 37.6 & 47.3 & 50.0 & 47.5 \\
SpaceR-7B~\cite{ouyang2025_spacer}
& 74.1 & 77.4 & 48.6 & 59.4 & 37.1 & 29.9 & 44.5 & 66.9 & 51.4 \\
VILASR-7B~\cite{wu2025_vilasr}
& 75.7 & 77.7 & 50.2 & 57.9 & 37.4 & 35.1 & 44.6 & 67.3 & 52.5 \\
SPAR-8B~\cite{zhang2025_spar}
& 72.3 & 89.1 & -- & -- & 63.3 & -- & 44.1 & -- & -- \\
G$^2$VLM-3B~\cite{hu2025_g2vlm_geometry_grounded}
& 13.6 & 6.3 & 1.6 & 13.3 & 37.4 & 48.3 & 27.2 & 1.5 & 22.0 \\
SpatialStack-4B~\cite{zhang2026_spatialstack_layered_geometrylanguage}
& 73.0 & 75.5 & 53.7 & 65.4 & 63.4 & 48.3 & 58.7 & 62.4 & 61.1 \\
SpatialStack-5B~\cite{zhang2026_spatialstack_layered_geometrylanguage}
& 79.0 & 90.3 & 55.3 & 74.1 & 71.1 & 41.4 & 65.6 & 77.1 & 67.4 \\
VLM-3R-7B~\cite{fan2025_vlm3r_visionlanguage_models}
& 71.5 & 71.9 & 53.7 & 65.0 & 43.2 & 42.1 & 60.9 & 68.2 & 57.6 \\
3DThinker-3B~\cite{chen2025_think_geometric_imagination}
& -- & 74.5 & -- & 54.8 & 52.3 & \textbf{62.7} & 53.2 & -- & -- \\
Cambrian-S-3B~\cite{yang2025_cambrians}
& 76.1 & 76.3 & 57.7 & 55.4 & 32.9 & 32.5 & 57.3 & 63.5 & 53.2 \\
GeoThinker-4B~\cite{li2026_thinking_geometry_active}
& 73.9 & 71.1 & 49.2 & 59.4 & 68.2 & 46.8 & 48.9 & 65.6 & 59.4 \\

\rowcolor{blue!5}
\multicolumn{10}{l}{\textit{\textbf{Ours}}} \\
SpatialStream (Qwen2.5-VL-3B)
& 75.7 & 84.7 & 55.7 & 70.2 & 68.1 & 48.6 & 59.8 & 62.5 & 63.7 \\
SpatialStream (Qwen3.5-4B)
& \textbf{79.9} & \textbf{91.0} & 58.9 & \textbf{74.5}
& \textbf{72.0} & 45.6 & \textbf{67.9} & \textbf{77.9} & \textbf{69.2} \\
\bottomrule
\end{tabular}
}
\caption{Performance comparison on spatial benchmarks. Best model results are
bolded. 
}
\label{tab:spatial_all}
\end{table*}

\subsection{Experiment Setup}
\noindent \textbf{Training Details.} 
For spatial data, we sample 140K examples from SPAR-234K~\cite{zheng2025_learning_from_videos}, 31K examples from VLM-3R~\cite{fan2025_vlm3r_visionlanguage_models}, and 1.9K examples from VSI-590K~\cite{yang2025_cambrians}. To preserve general visual understanding, 38K general visual instruction examples from LLaVA-Hound-64K~\cite{zheng2025_learning_from_videos} are included, resulting in near 200K training examples in total, following \citet{zhang2026_spatialstack_layered_geometrylanguage}. During training, the 3D foundation model is frozen and serves as a source of geometric representations. We instantiate SpatialStream on two base VLMs, Qwen2.5-VL-3B~\cite{bai2025qwen25vl} and Qwen3.5-4B~\cite{qwen2026_qwen35}.

\noindent \textbf{Benchmarks.}
We evaluate spatial reasoning performance on a diverse set of benchmarks, including CV-Bench~\cite{tong2024cambrian1}, SPBench~\cite{li2025_spatialladder}, SPAR-Bench~\cite{zhang2025_spar}, MindCube~\cite{yin2025_spatial_mental_modeling}, VSI-Bench~\cite{yang2025_thinking_space}, and EmbSpatial~\cite{du2024_embspatial_bench}. These benchmarks cover a wide range of spatial reasoning abilities, such as single-image and multi-view spatial understanding, 2D/3D spatial relations, distance estimation, object-size reasoning, viewpoint transformation. In addition, we evaluate general multimodal capability on MathVista~\cite{lu2024_mathvista}, MME~\cite{fu2025_mme}, ScienceQA~\cite{lu2022_scienceqa}, BLINK~\cite{fu2024_blink}, and Video-MME~\cite{fu2025_video_mme} to examine the preservation of general visual ability of VLMs.

\subsection{Main Results}
\begin{figure}[t]
    \centering
    \includegraphics[
        width=0.9\columnwidth,
        trim=0 0 0 0,
        clip
    ]{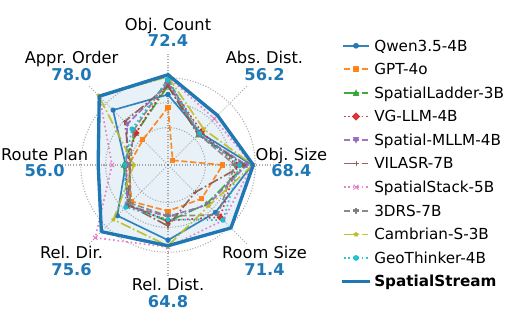}
    \vspace{-7pt}
    \caption{Detail performance on VSI-Bench.}
    \label{fig:vsi}
\end{figure}

\noindent \textbf{Performance on Spatial Reasoning.} 
Tab.~\ref{tab:spatial_all} reports the results on multiple spatial reasoning benchmarks and the radar plot in Fig.~\ref{fig:vsi} provides a detailed performance on VSI-Bench. SpatialStream substantially outperforming the original Qwen3.5-4B baseline and achieves the best overall performance among all compared models. It surpasses both general-purpose VLMs and spatially enhanced models, including methods trained with large-scale spatial reasoning data and methods that incorporate 3D foundation models. 
When built on Qwen2.5-VL-3B, SpatialStream also yields consistent improvements in spatial reasoning performance, demonstrating the transferability of our method across different base VLMs. The results show the effectiveness of compensating deficient internal regions using stable geometric representations. We use SpatialStream built on Qwen3.5-4B as the default configuration in the following analysis.

\noindent \textbf{Performance on General Visual Tasks.} 
As shown in Tab.~\ref{tab:general}, SpatialStream preserves general multimodal performance. It achieves a higher average score than the base model and outperforms the finetuning-only, input-level injection, and manually specified layer-injection methods. This suggests that SpatialStream does not trade general visual-semantic capability for spatial reasoning performance. Instead, by injecting geometric information into localized spatially demanded regions, it enhances spatial reasoning while avoiding disturbance to general semantic processing.

\begin{table}[t]
    \centering
    \small
    \setlength{\tabcolsep}{2pt}
    \renewcommand{\arraystretch}{1.15}

    \resizebox{\columnwidth}{!}{%
    \begin{tabular}{lcccccc}
        \toprule
        \textbf{Model}
        & \textbf{MathVista}
        & \textbf{MME}
        & \textbf{ScienceQA}
        & \textbf{BLINK}
        & \textbf{VideoMME}
        & \textbf{Avg.} \\
        \midrule

        \rowcolor{gray!15}
        Qwen3.5-4B
        & 59.0 & 78.0 & 84.3 & 61.1 & 62.4 & 68.9 \\

        Qwen3.5-4B (sft)
        & \textbf{62.6} & 83.5 & 88.3 & 56.1
        & \textbf{66.1} & 71.3 \\

        VG-LLM$^{*}$
        & 61.7 & 84.9 & 87.7 & 55.5 & 65.9 & 71.1 \\

        SpatialStack
        & 61.9 & \textbf{85.1} & 88.0 & 54.0 & 63.7 & 70.5 \\

        VG-LLM
        & 48.3 & 62.1 & 80.1 & 48.9 & 57.4 & 59.4 \\

        G$^2$VLM
        & 15.7 & 8.0 & 22.7 & 22.3 & 10.5 & 15.8 \\

        GeoThinker
        & 52.4 & 63.2 & 74.4 & \textbf{64.0} & 54.5 & 61.7 \\

        SpatialStream
        & 62.3 & \textbf{85.1} & \textbf{88.4}
        & 56.3 & 65.4 & \textbf{71.5} \\

        \bottomrule
    \end{tabular}%
    }
    \caption{Performance on general multimodal
    benchmarks. VG-LLM$^{*}$ is our input-level fusion
    variant following VG-LLM, trained with same data and
    backbone as SpatialStream.}
    \label{tab:general}
\end{table}

\subsection{Ablation Studies}
\noindent \textbf{Injection Position. } 
Tab.~\ref{tab:ablation_position} compares different choices of injection positions. We observe that introducing geometric information at the input side or at manually specified early layers only brings limited gains over the finetuning-only baseline, since such fixed strategies do not account for where spatial processing is missing inside the model. Random injection also yields suboptimal improvements, further suggesting that the benefit of geometric injection is highly dependent on its internal location. In contrast, SpatialStream achieves the best overall performance by injecting geometry into the spatially demanded regions identified by our internal structure analysis. 
This demonstrates that not all VLM layers or blocks require geometric information equally. Injecting spatial information into the regions where the model actually requires geometric compensation is crucial for effective spatial reasoning enhancement.

We further study the effect of the geometry source layers. When we keep the localized VLM target regions but use only the final VGGT layer, the \textit{Fixed-G23} variant obtains 66.13, outperforming input-side and manually specified injection, confirming the value of VLM-side deficiency localization. When using the multi-layer geometry representations selected by our internal structure analysis, the performance improves to 67.60, supporting that intermediate stable and information-rich geometry representations of the 3D foundation model are more suitable for spatial injection.
These results indicate that both where to inject and what to inject are necessary for the final performance gain.

\begin{table}[t]
\centering
\small
\setlength{\tabcolsep}{3pt}
\renewcommand{\arraystretch}{1.05}

\begin{tabular}{l|ccccc|c}
\toprule
\textbf{Model}
& \makecell{\textbf{CV.}}
& \makecell{\textbf{SP.}}
& \makecell{\textbf{SPAR.}}
& \makecell{\textbf{MC.}}
& \makecell{\textbf{VSI.}}
& \textbf{Avg.} \\
\midrule
Qwen3.5
& 82.1 & 53.3 & 31.5 & 38.5 & 53.6 & 51.8 \\
Qwen3.5 (sft)
& 84.5 & 63.2 & 69.6 & 42.3 & 63.6 & 64.6 \\
\midrule
VG-LLM*
& 84.8 & 63.9 & 69.7 & 41.2 & 65.8 & 65.1 \\

SpatialStack
& 84.7 & 64.7 & 71.1 & 41.4 & 65.6 & 65.5 \\
Random
& 85.5 & 63.7 & 69.8 & 44.4 & 64.6 & 65.6 \\
Fixed-G23
& \textbf{85.8} & 65.7 & 70.3 & 42.8 & 66.1 & 66.1 \\
SpatialStream
& 85.5 & \textbf{66.7} & \textbf{72.0} & \textbf{45.6} & \textbf{67.9} & \textbf{67.5} \\ 
\bottomrule
\end{tabular}
\caption{Injection position and geometry source layers ablation. We compare input-level fusion (VG-LLM$^{*}$), specified early-layer injection (SpatialStack), random VLM structure with identified geometry layer (Random), and localized VLM structure with the final VGGT layer (Fixed-G23). CV., SP., SPAR., MC., and VSI. denote CV-Bench, SP-Bench, SPAR-Bench, MindCube, and VSI-Bench, respectively.}
\label{tab:ablation_position}
\end{table}

\begin{table}[t]
\centering
\resizebox{\linewidth}{!}{
\begin{tabular}{l|ccccc|c}
\toprule
\textbf{Model}
& \makecell{\textbf{CV.}}
& \makecell{\textbf{SP.}}
& \makecell{\textbf{SPAR.}}
& \makecell{\textbf{MC.}}
& \makecell{\textbf{VSI.}}
& \textbf{Avg.} \\
\midrule
Layer level
& 84.8 & 64.2 & 71.2 & 44.9 & 66.5 & 66.3 \\
Module level
& \textbf{85.5} & \textbf{66.7} & \textbf{72.0} & \textbf{45.6} & \textbf{67.9} & \textbf{67.5} \\
\bottomrule
\end{tabular}
}
\caption{Fusion granularity ablation. }
\label{tab:ablation_full_cross_add}
\end{table}

\begin{table}[t]
\centering
\small
\setlength{\tabcolsep}{3pt}
\renewcommand{\arraystretch}{1.05}
\begin{tabular}{c|ccccc|c}
\toprule
\textbf{Model}
& \makecell{\textbf{CV.}}
& \makecell{\textbf{SP.}}
& \makecell{\textbf{SPAR.}}
& \makecell{\textbf{MC.}}
& \makecell{\textbf{VSI.}}
& \textbf{Avg.} \\
\midrule
EarlyFusion-$\pi^3$ & 84.9 & 63.0 & 71.7 & 41.2 & 64.9 & 65.1 \\
SpatialStream-$\pi^3$  & 84.9 & \textbf{65.2} & \textbf{71.9} & \textbf{44.6} & \textbf{65.2} & \textbf{66.4} \\
\bottomrule
\end{tabular}
\caption{Source 3D foundation models ablation.}
\label{tab:ablation_3d_models}
\end{table}

\noindent \textbf{Injection Granularity.}
Tab.~\ref{tab:ablation_full_cross_add} presents the effect of injection granularity. 
The \textit{Layer level} variant maps the selected blocks back to corresponding layers and performs layer injection, yielding gains over base model. This shows that layer-level localization can already capture useful spatial demand. Nevertheless, our block-level injection achieves the best performance, suggesting that localizing attention/MLP substructures enables more precise compensation for spatial processing weaknesses.

\noindent \textbf{Geometry Backbone. } 
We evaluate the compatibility of SpatialStream with different 3D foundation models. Specifically, we adapt SpatialStream to $\pi^3$~\cite{wang2026pi3} and compare it with a fixed early layer injection paradigm \textit{EarlyFusion-$\pi^3$} as the SpatialStack design. As Tab.~\ref{tab:ablation_3d_models} shows, SpatialStream achieves superior performance, demonstrating that our method is not tied to a single geometry backbone and can generalize to different 3D foundation models.

\begin{figure}[t]
    \centering
    \includegraphics[width=0.98\linewidth]{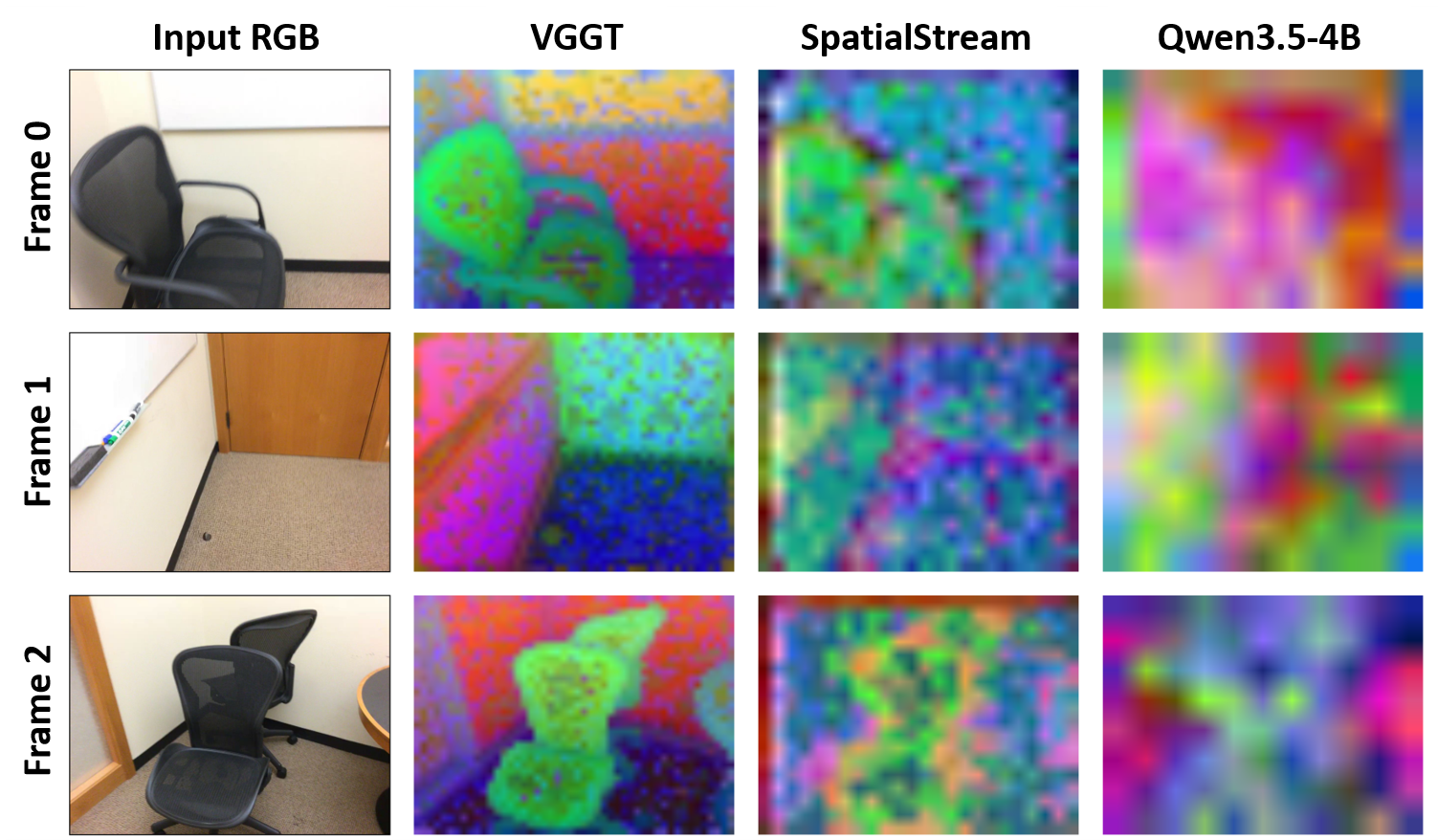}
    \caption{PCA visualization on visual representations.
    }
    \label{fig:pca_compare}
\end{figure}

\noindent \textbf{Visualization.}
To qualitatively examine how SpatialStream changes internal representations, we conduct PCA visualization on intermediate visual token features from VGGT, base VLM, and SpatialStream. As shown in Fig.~\ref{fig:pca_compare}, VGGT exhibits clearer object contoursa and structural boundaries, reflecting its strong geometric representation. In contrast, Qwen3.5 produces relatively noisy feature maps, where object boundaries and spatial layouts are not separated. After injection, SpatialStream produces more distinguishable object regions and sharper structural edges than the original VLM. 
In addition, the topological visualization in supplementary material shows that SpatialStream substantially increases the birth frequency of long-lived topological structures within intermediate layers. 
These suggest that SpatialStream transfers the geometry-aware organization of 3D foundation models into VLM internal representations, thereby promoting the formation of an internal spatial processing pathway.

\section{Conclusion}
In this paper, we reveal the absence of an internal spatial processing pathway in VLMs, exposing a potential structural cause behind the weak spatial reasoning. Based on this finding, we propose SpatialStream, an internal structure-guided adaptive spatial injection framework. SpatialStream localizes spatially deficient regions within VLMs and identifies stable, information-rich representations from 3D foundation models, then injects these geometric features into VLMs in a targeted manner. 
Extensive experiments demonstrate the superiority of SpatialStream in improving spatial reasoning performance while preserving general multimodal ablities.

\section*{Acknowledgments}
This work was supported by the Shanghai Municipal Commission of Economy and Informatization Program, China (No. 2025-GZL-RGCN-02009), the China National Accreditation Service for Conformity Assessment (CNAS) project (No. 2025CNAS16), and the National Natural Science Foundation of China under Grant (No. 12471501).

\FloatBarrier
\bibliography{aaai2027}

@inproceedings{li2023blip2,
  title = {{BLIP}-2: Bootstrapping Language-Image Pre-training with Frozen Image Encoders and Large Language Models},
  author = {Li, Junnan and Li, Dongxu and Savarese, Silvio and Hoi, Steven},
  booktitle = {Proceedings of the 40th International Conference on Machine Learning},
  pages = {19730--19742},
  year = {2023},
  volume = {202}
}

@article{bai2025qwen25vl,
  title = {Qwen2.5-{VL} Technical Report},
  author = {Bai, Shuai and Chen, Keqin and Liu, Xuejing and Wang, Jialin and Ge, Wenbin and Song, Sibo and Dang, Kai and Wang, Peng and Wang, Shijie and Tang, Jun and Zhong, Humen and Zhu, Yuanzhi and Yang, Mingkun and Li, Zhaohai and Wan, Jianqiang and Wang, Pengfei and Ding, Wei and Fu, Zheren and Xu, Yiheng and Ye, Jiabo and Zhang, Xi and Xie, Tianbao and Cheng, Zesen and Zhang, Hang and Yang, Zhibo and Xu, Haiyang and Lin, Junyang},
  journal = {arXiv preprint arXiv:2502.13923},
  year = {2025},
  url = {https://arxiv.org/abs/2502.13923},
  eprint = {2502.13923},
  archivePrefix = {arXiv},
  primaryClass = {cs.CV}
}

@inproceedings{fan2025_vlm3r_visionlanguage_models,
  title = {{VLM}-3R: Vision-Language Models Augmented with Instruction-Aligned 3D Reconstruction},
  author = {Fan, Zhiwen and Zhang, Jian and Li, Renjie and Zhang, Junge and Chen, Runjin and Hu, Hezhen and Wang, Kevin and Wang, Peihao and Qu, Huaizhi and Zhou, Shijie and Wang, Dilin and Yan, Zhicheng and Xu, Hongyu and Theiss, Justin and Chen, Tianlong and Li, Jiachen and Tu, Zhengzhong and Wang, Zhangyang and Ranjan, Rakesh},
  booktitle = {Proceedings of the IEEE/CVF Conference on Computer Vision and Pattern Recognition},
  pages = {31054--31065},
  month = jun,
  year = {2026},
  url = {https://openaccess.thecvf.com/content/CVPR2026/html/Fan_VLM-3R_Vision-Language_Models_Augmented_with_Instruction-Aligned_3D_Reconstruction_CVPR_2026_paper.html}
}

@inproceedings{hu2025_g2vlm_geometry_grounded,
  title = {{G$^2$VLM}: Geometry Grounded Vision Language Model with Unified 3D Reconstruction and Spatial Reasoning},
  author = {Hu, Wenbo and Lin, Jingli and Long, Yilin and Ran, Yunlong and Jiang, Lihan and Wang, Yifan and Zhu, Chenming and Xu, Runsen and Wang, Tai and Pang, Jiangmiao},
  booktitle = {Proceedings of the IEEE/CVF Conference on Computer Vision and Pattern Recognition},
  pages = {9535--9546},
  month = jun,
  year = {2026},
  url = {https://openaccess.thecvf.com/content/CVPR2026/html/Hu_G2VLM_Geometry_Grounded_Vision_Language_Model_with_Unified_3D_Reconstruction_CVPR_2026_paper.html}
}

@inproceedings{huang2025_3drs_mllms_need,
  title = {3DRS: {MLLMs} Need 3D-Aware Representation Supervision for Scene Understanding},
  author = {Huang, Xiaohu and Wu, Jingjing and Xie, Qunyi and Han, Kai},
  booktitle = {Advances in Neural Information Processing Systems},
  pages = {67961--67988},
  volume = {38},
  year = {2025}
}

@inproceedings{zheng2025_learning_from_videos,
  title = {Learning from Videos for 3D World: Enhancing {MLLMs} with 3D Vision Geometry Priors},
  author = {Zheng, Duo and Huang, Shijia and Li, Yanyang and Wang, Liwei},
  booktitle = {Advances in Neural Information Processing Systems},
  pages = {20560--20586},
  volume = {38},
  year = {2025},
  url = {https://proceedings.neurips.cc/paper_files/paper/2025/hash/1d8dc55c1f6cf124af840ce1d92d1896-Abstract-Conference.html}
}

@inproceedings{zhang2026_spatialstack_layered_geometrylanguage,
  title = {SpatialStack: Layered Geometry-Language Fusion for 3D {VLM} Spatial Reasoning},
  author = {Zhang, Jian and Zhou, Shijie and Liu, Bangya and Kadambi, Achuta and Fan, Zhiwen},
  booktitle = {Proceedings of the IEEE/CVF Conference on Computer Vision and Pattern Recognition},
  pages = {38678--38688},
  month = jun,
  year = {2026},
  url = {https://openaccess.thecvf.com/content/CVPR2026/html/Zhang_SpatialStack_Layered_Geometry-Language_Fusion_for_3D_VLM_Spatial_Reasoning_CVPR_2026_paper.html}
}

@inproceedings{wu2025_spatialmllm_boosting_mllm,
  title = {Spatial-{MLLM}: Boosting {MLLM} Capabilities in Visual-based Spatial Intelligence},
  author = {Wu, Diankun and Liu, Fangfu and Hung, Yi-Hsin and Duan, Yueqi},
  booktitle = {Advances in Neural Information Processing Systems},
  pages = {13569--13597},
  volume = {38},
  year = {2025},
  url = {https://proceedings.neurips.cc/paper_files/paper/2025/hash/142b166c8b18b43774c4f0e0c1e9948e-Abstract-Conference.html}
}

@inproceedings{li2026_thinking_geometry_active,
  title = {Thinking with Geometry: Active Geometry Integration for Spatial Reasoning},
  author = {Li, Haoyuan and Cao, Qihang and Tang, Tao and Xiang, Kun and Guo, Zihan and Han, Jianhua and Bian, Jia-Wang and Xu, Hang and Liang, Xiaodan},
  booktitle = {International Conference on Machine Learning},
  year = {2026},
  url = {https://openreview.net/forum?id=2mEC3bPBlS}
}

@inproceedings{chen2025_think_geometric_imagination,
  title = {Think with 3D: Geometric Imagination Grounded Spatial Reasoning from Limited Views},
  author = {Chen, Zhangquan and Zhang, Manyuan and Yu, Xinlei and Luo, Xufang and Sun, Mingze and Pan, Zihao and An, Xiang and Feng, Yan and Pei, Peng and Cai, Xunliang and Huang, Ruqi},
  booktitle = {Proceedings of the IEEE/CVF Conference on Computer Vision and Pattern Recognition},
  pages = {2613--2624},
  month = jun,
  year = {2026},
  url = {https://openaccess.thecvf.com/content/CVPR2026/html/Chen_Think_with_3D_Geometric_Imagination_Grounded_Spatial_Reasoning_from_Limited_CVPR_2026_paper.html}
}

@inproceedings{kamath2023whatsup,
  title={What's ``up'' with vision-language models? Investigating their struggle with spatial reasoning},
  author={Kamath, Amita and Hessel, Jack and Chang, Kai-Wei},
  booktitle={Proceedings of the 2023 Conference on Empirical Methods in Natural Language Processing},
  pages={9161--9175},
  year={2023},
  url={https://aclanthology.org/2023.emnlp-main.568/}
}

@inproceedings{xu2024_pointllm,
  title = {{PointLLM}: Empowering Large Language Models to Understand Point Clouds},
  author = {Xu, Runsen and Wang, Xiaolong and Wang, Tai and Chen, Yilun and Pang, Jiangmiao and Lin, Dahua},
  booktitle = {Computer Vision -- ECCV 2024},
  pages = {131--147},
  year = {2024},
  doi = {10.1007/978-3-031-72698-9_8},
  url = {https://doi.org/10.1007/978-3-031-72698-9_8}
}

@inproceedings{hong2023_3dllm,
  title = {3D-{LLM}: Injecting the 3D World into Large Language Models},
  author = {Hong, Yining and Zhen, Haoyu and Chen, Peihao and Zheng, Shuhong and Du, Yilun and Chen, Zhenfang and Gan, Chuang},
  booktitle = {Advances in Neural Information Processing Systems},
  volume = {36},
  pages = {20482--20494},
  year = {2023},
  doi = {10.52202/075280-0900},
  url = {https://proceedings.neurips.cc/paper_files/paper/2023/hash/413885e70482b95dcbeeddc1daf39177-Abstract-Conference.html}
}

@inproceedings{zhu2025_llava3d,
  title = {{LLaVA}-3D: A Simple yet Effective Pathway to Empowering {LMMs} with 3D Capabilities},
  author = {Zhu, Chenming and Wang, Tai and Zhang, Wenwei and Pang, Jiangmiao and Liu, Xihui},
  booktitle = {Proceedings of the IEEE/CVF International Conference on Computer Vision},
  pages = {4295--4305},
  month = oct,
  year = {2025},
  url = {https://openaccess.thecvf.com/content/ICCV2025/html/Zhu_LLaVA-3D_A_Simple_yet_Effective_Pathway_to_Empowering_LMMs_with_ICCV_2025_paper.html}
}

@inproceedings{zheng2025_video3dllm,
  title = {Video-3D {LLM}: Learning Position-Aware Video Representation for 3D Scene Understanding},
  author = {Zheng, Duo and Huang, Shijia and Wang, Liwei},
  booktitle = {Proceedings of the IEEE/CVF Conference on Computer Vision and Pattern Recognition},
  pages = {8995--9006},
  month = jun,
  year = {2025},
  url = {https://openaccess.thecvf.com/content/CVPR2025/html/Zheng_Video-3D_LLM_Learning_Position-Aware_Video_Representation_for_3D_Scene_Understanding_CVPR_2025_paper.html}
}

@inproceedings{chen2024_spatialvlm,
  title = {{SpatialVLM}: Endowing Vision-Language Models with Spatial Reasoning Capabilities},
  author = {Chen, Boyuan and Xu, Zhuo and Kirmani, Sean and Ichter, Brian and Sadigh, Dorsa and Guibas, Leonidas and Xia, Fei},
  booktitle = {Proceedings of the IEEE/CVF Conference on Computer Vision and Pattern Recognition},
  pages = {14455--14465},
  month = jun,
  year = {2024},
  url = {https://openaccess.thecvf.com/content/CVPR2024/html/Chen_SpatialVLM_Endowing_Vision-Language_Models_with_Spatial_Reasoning_Capabilities_CVPR_2024_paper.html}
}

@inproceedings{valeriani2023geometry,
  title={The geometry of hidden representations of large transformer models},
  author={Valeriani, Lucrezia and Doimo, Diego and Cuturello, Francesca and Laio, Alessandro and Ansuini, Alessio and Cazzaniga, Alberto},
  booktitle={Advances in Neural Information Processing Systems},
  volume={36},
  pages={51234--51252},
  year={2023},
  url={https://proceedings.neurips.cc/paper_files/paper/2023/hash/a0e66093d7168b40246af1cddc025daa-Abstract-Conference.html}
}

@inproceedings{lad2406remarkable,
  title={Remarkable Robustness of {LLMs}: Stages of Inference?},
  author={Lad, Vedang and Lee, Jin Hwa and Gurnee, Wes and Tegmark, Max},
  booktitle={Advances in Neural Information Processing Systems},
  pages={130050--130083},
  volume={38},
  year={2025},
  url={https://proceedings.neurips.cc/paper_files/paper/2025/hash/bcad07d4bfab51243efaa08b8ed475b3-Abstract-Conference.html}
}

@misc{qwen2026_qwen35,
  title = {Qwen3.5: Accelerating Productivity with Native Multimodal Agents},
  author = {{Qwen Team}},
  year = {2026},
  howpublished = {\url{https://qwen.ai/blog?id=qwen3.5}}
}

@article{openai2024_gpt4o,
  title = {{GPT}-4o System Card},
  author = {{OpenAI}},
  journal = {arXiv preprint arXiv:2410.21276},
  year = {2024},
  url = {https://arxiv.org/abs/2410.21276},
  eprint = {2410.21276},
  archivePrefix = {arXiv}
}

@article{comanici2025_gemini25,
  title = {Gemini 2.5: Pushing the Frontier with Advanced Reasoning, Multimodality, Long Context, and Next Generation Agentic Capabilities},
  author = {Comanici, Gheorghe and others},
  journal = {arXiv preprint arXiv:2507.06261},
  year = {2025},
  url = {https://arxiv.org/abs/2507.06261},
  eprint = {2507.06261},
  archivePrefix = {arXiv}
}

@article{li2024_llavaonevision,
  title = {{LLaVA-OneVision}: Easy Visual Task Transfer},
  author = {Li, Bo and Zhang, Yuanhan and Guo, Dong and Zhang, Renrui and Li, Feng and Zhang, Hao and Zhang, Kaichen and Zhang, Peiyuan and Li, Yanwei and Liu, Ziwei and Li, Chunyuan},
  journal = {Transactions on Machine Learning Research},
  volume = {2025},
  year = {2025},
  url = {https://openreview.net/forum?id=zKv8qULV6n}
}

@article{zhu2025_internvl3,
  title = {{InternVL3}: Exploring Advanced Training and Test-Time Recipes for Open-Source Multimodal Models},
  author = {Zhu, Jinguo and Wang, Weiyun and Chen, Zhe and Liu, Zhaoyang and Ye, Shenglong and Gu, Lixin and Hao, Tian and Duan, Yuchen and others},
  journal = {arXiv preprint arXiv:2504.10479},
  year = {2025},
  url = {https://arxiv.org/abs/2504.10479},
  eprint = {2504.10479},
  archivePrefix = {arXiv}
}

@misc{remyxai2025_spaceqwen,
  title = {{SpaceQwen2.5-VL-3B-Instruct}},
  author = {{Remyx AI}},
  year = {2025},
  howpublished = {\url{https://huggingface.co/remyxai/SpaceQwen2.5-VL-3B-Instruct}},
  note = {Model card}
}

@inproceedings{li2025_spatialladder,
  title = {SpatialLadder: Progressive Training for Spatial Reasoning in Vision-Language Models},
  author = {Li, Hongxing and Li, Dingming and Wang, Zixuan and Yan, Yuchen and Wu, Hang and Zhang, Wenqi and Shen, Yongliang and Lu, Weiming and Xiao, Jun and Zhuang, Yueting},
  booktitle = {International Conference on Learning Representations},
  year = {2026},
  url = {https://openreview.net/forum?id=KtrFXlvgrK}
}

@article{ouyang2025_spacer,
  title = {SpaceR: Reinforcing {MLLMs} in Video Spatial Reasoning},
  author = {Ouyang, Kun and Liu, Yuanxin and Wu, Haoning and Liu, Yi and Zhou, Hao and Zhou, Jie and Meng, Fandong and Sun, Xu},
  journal = {arXiv preprint arXiv:2504.01805},
  year = {2025},
  url = {https://arxiv.org/abs/2504.01805},
  eprint = {2504.01805},
  archivePrefix = {arXiv}
}

@inproceedings{wu2025_vilasr,
  title = {Reinforcing Spatial Reasoning in Vision-Language Models with Interwoven Thinking and Visual Drawing},
  author = {Wu, Junfei and Guan, Jian and Feng, Kaituo and Liu, Qiang and Wu, Shu and Wang, Liang and Wu, Wei and Tan, Tieniu},
  booktitle = {Advances in Neural Information Processing Systems},
  pages = {143297--143330},
  volume = {38},
  year = {2025}
}

@inproceedings{zhang2025_spar,
  title = {From Flatland to Space: Teaching Vision-Language Models to Perceive and Reason in 3D},
  author = {Zhang, Jiahui and Chen, Yurui and Xu, Yueming and Huang, Ze and Mei, Jilin and Chen, Chunhui and Zhou, Yanpeng and Yuan, Yu-Jie and Cai, Xinyue and Huang, Guowei and Quan, Xingyue and Xu, Hang and Zhang, Li},
  booktitle = {Advances in Neural Information Processing Systems},
  volume = {38},
  year = {2025}
}

@inproceedings{zhang-etal-2024-loraprune,
    title = {{L}o{RAP}rune: Structured Pruning Meets Low-Rank Parameter-Efficient Fine-Tuning},
    author = {Zhang, Mingyang  and
      Chen, Hao  and
      Shen, Chunhua  and
      Yang, Zhen  and
      Ou, Linlin  and
      Yu, Xinyi  and
      Zhuang, Bohan},
    booktitle = {Findings of the Association for Computational Linguistics: ACL 2024},
    year = {2024},
    pages = {3013--3026},
}

@inproceedings{yang2025_cambrians,
  title = {Cambrian-S: Towards Spatial Supersensing in Video},
  author = {Yang, Shusheng and Yang, Jihan and Huang, Pinzhi and Brown, Ellis and Yang, Zihao and Yu, Yue and Tong, Shengbang and Zheng, Zihan and Xu, Yifan and Wang, Muhan and Lu, Daohan and Fergus, Rob and LeCun, Yann and Li, Fei-Fei and Xie, Saining},
  booktitle = {International Conference on Learning Representations},
  year = {2026},
  url = {https://openreview.net/forum?id=rBFDvZu6pb}
}

@article{mishkin1983object,
  title = {Object Vision and Spatial Vision: Two Cortical Pathways},
  author = {Mishkin, Mortimer and Ungerleider, Leslie G. and Macko, Kathleen A.},
  journal = {Trends in Neurosciences},
  volume = {6},
  pages = {414--417},
  year = {1983},
  doi = {10.1016/0166-2236(83)90190-X},
  url = {https://doi.org/10.1016/0166-2236(83)90190-X}
}

@article{ungerleider1994what_where,
  title = {{``What'' and ``Where'' in the Human Brain}},
  author = {Ungerleider, Leslie G. and Haxby, James V.},
  journal = {Current Opinion in Neurobiology},
  volume = {4},
  number = {2},
  pages = {157--165},
  year = {1994},
  doi = {10.1016/0959-4388(94)90066-3},
  url = {https://doi.org/10.1016/0959-4388(94)90066-3}
}

@inproceedings{yang2025_thinking_space,
  title = {Thinking in Space: How Multimodal Large Language Models See, Remember, and Recall Spaces},
  author = {Yang, Jihan and Yang, Shusheng and Gupta, Anjali W. and Han, Rilyn and Li, Fei-Fei and Xie, Saining},
  booktitle = {Proceedings of the IEEE/CVF Conference on Computer Vision and Pattern Recognition},
  pages = {10632--10643},
  year = {2025}
}

@inproceedings{wang2025vggt,
  title = {{VGGT}: Visual Geometry Grounded Transformer},
  author = {Wang, Jianyuan and Chen, Minghao and Karaev, Nikita and Vedaldi, Andrea and Rupprecht, Christian and Novotny, David},
  booktitle = {Proceedings of the IEEE/CVF Conference on Computer Vision and Pattern Recognition},
  pages = {5294--5306},
  month = jun,
  year = {2025},
  url = {https://openaccess.thecvf.com/content/CVPR2025/html/Wang_VGGT_Visual_Geometry_Grounded_Transformer_CVPR_2025_paper.html}
}

@inproceedings{wang2026pi3,
  title = {{$\pi^3$: Permutation-Equivariant Visual Geometry Learning}},
  author = {Wang, Yifan and Zhou, Jianjun and Zhu, Haoyi and Chang, Wenzheng and Zhou, Yang and Li, Zizun and Chen, Junyi and Pang, Jiangmiao and Shen, Chunhua and He, Tong},
  booktitle = {International Conference on Learning Representations},
  year = {2026},
  url = {https://openreview.net/forum?id=DTQIjngDta}
}

@inproceedings{tong2024cambrian1,
  title = {Cambrian-1: A Fully Open, Vision-Centric Exploration of Multimodal {LLMs}},
  author = {Tong, Shengbang and Brown, Ellis and Wu, Penghao and Woo, Sanghyun and Middepogu, Manoj and Akula, Sai Charitha and Yang, Jihan and Yang, Shusheng and Iyer, Adithya and Pan, Xichen and Wang, Austin and Fergus, Rob and LeCun, Yann and Xie, Saining},
  booktitle = {Advances in Neural Information Processing Systems},
  volume = {37},
  year = {2024},
  url = {https://papers.nips.cc/paper_files/paper/2024/hash/9ee3a664ccfeabc0da16ac6f1f1cfe59-Abstract-Conference.html}
}

@inproceedings{yin2025_spatial_mental_modeling,
  title = {{MindCube}: Spatial Mental Modeling from Limited Views},
  author = {Wang, Qineng and Yin, Baiqiao and Zhang, Pingyue and Zhang, Jianshu and Wang, Kangrui and Wang, Zihan and Zhang, Jieyu and Chandrasegaran, Keshigeyan and Liu, Han and Krishna, Ranjay and Xie, Saining and Wu, Jiajun and Li, Fei-Fei and Li, Manling},
  booktitle = {International Conference on Learning Representations},
  year = {2026},
  url = {https://openreview.net/forum?id=0FhrtdKLtD}
}

@inproceedings{du2024_embspatial_bench,
  title = {{EmbSpatial-Bench}: Benchmarking Spatial Understanding for Embodied Tasks with Large Vision-Language Models},
  author = {Du, Mengfei and Wu, Binhao and Li, Zejun and Huang, Xuanjing and Wei, Zhongyu},
  booktitle = {Proceedings of the 62nd Annual Meeting of the Association for Computational Linguistics (Volume 2: Short Papers)},
  pages = {346--355},
  year = {2024},
  doi = {10.18653/v1/2024.acl-short.33},
  url = {https://aclanthology.org/2024.acl-short.33/}
}

@inproceedings{lu2024_mathvista,
  title = {{MathVista}: Evaluating Mathematical Reasoning of Foundation Models in Visual Contexts},
  author = {Lu, Pan and Bansal, Hritik and Xia, Tony and Liu, Jiacheng and Li, Chunyuan and Hajishirzi, Hannaneh and Cheng, Hao and Chang, Kai-Wei and Galley, Michel and Gao, Jianfeng},
  booktitle = {International Conference on Learning Representations},
  year = {2024},
  url = {https://openreview.net/forum?id=KUNzEQMWU7}
}

@inproceedings{fu2025_mme,
  title = {{MME}: A Comprehensive Evaluation Benchmark for Multimodal Large Language Models},
  author = {Fu, Chaoyou and Chen, Peixian and Shen, Yunhang and Qin, Yulei and Zhang, Mengdan and Lin, Xu and Yang, Jinrui and Zheng, Xiawu and Li, Ke and Sun, Xing and Wu, Yunsheng and Ji, Rongrong and Shan, Caifeng and He, Ran},
  booktitle = {Advances in Neural Information Processing Systems},
  volume = {38},
  year = {2025},
  url = {https://proceedings.neurips.cc/paper_files/paper/2025/hash/d79a27cf2772fe00be7f341efc0eb517-Abstract-Datasets_and_Benchmarks_Track.html}
}

@inproceedings{lu2022_scienceqa,
  title = {Learn to Explain: Multimodal Reasoning via Thought Chains for Science Question Answering},
  author = {Lu, Pan and Mishra, Swaroop and Xia, Tanglin and Qiu, Liang and Chang, Kai-Wei and Zhu, Song-Chun and Tafjord, Oyvind and Clark, Peter and Kalyan, Ashwin},
  booktitle = {Advances in Neural Information Processing Systems},
  volume = {35},
  pages = {2507--2521},
  year = {2022},
  url = {https://proceedings.neurips.cc/paper_files/paper/2022/hash/11332b6b6cf4485b84afadb1352d3a9a-Abstract-Conference.html}
}

@inproceedings{fu2024_blink,
  title = {{BLINK}: Multimodal Large Language Models Can See but Not Perceive},
  author = {Fu, Xingyu and Hu, Yushi and Li, Bangzheng and Feng, Yu and Wang, Haoyu and Lin, Xudong and Roth, Dan and Smith, Noah A. and Ma, Wei-Chiu and Krishna, Ranjay},
  booktitle = {Proceedings of the European Conference on Computer Vision},
  pages = {148--166},
  year = {2024},
  doi = {10.1007/978-3-031-73337-6_9},
  url = {https://doi.org/10.1007/978-3-031-73337-6_9}
}

@inproceedings{fu2025_video_mme,
  title = {{Video-MME}: The First-Ever Comprehensive Evaluation Benchmark of Multi-modal {LLMs} in Video Analysis},
  author = {Fu, Chaoyou and Dai, Yuhan and Luo, Yongdong and Li, Lei and Ren, Shuhuai and Zhang, Renrui and Wang, Zihan and Zhou, Chenyu and Shen, Yunhang and Zhang, Mengdan and Chen, Peixian and Li, Yanwei and Lin, Shaohui and Zhao, Sirui and Li, Ke and Xu, Tong and Zheng, Xiawu and Chen, Enhong and Shan, Caifeng and He, Ran and Sun, Xing},
  booktitle = {Proceedings of the IEEE/CVF Conference on Computer Vision and Pattern Recognition},
  pages = {24108--24118},
  year = {2025},
  url = {https://openaccess.thecvf.com/content/CVPR2025/html/Fu_Video-MME_The_First-Ever_Comprehensive_Evaluation_Benchmark_of_Multi-modal_LLMs_in_CVPR_2025_paper.html}
}

@inproceedings{ma2023llmpruner,
  title = {{LLM-Pruner}: On the Structural Pruning of Large Language Models},
  author = {Ma, Xinyin and Fang, Gongfan and Wang, Xinchao},
  booktitle = {Advances in Neural Information Processing Systems},
  volume = {36},
  pages = {21702--21720},
  year = {2023},
  doi = {10.52202/075280-0950}
}

@inproceedings{topological,
  title = {Persistent Topological Features in Large Language Models},
  author = {Gardinazzi, Yuri and Viswanathan, Karthik and Panerai, Giada and Ansuini, Alessio and Cazzaniga, Alberto and Biagetti, Matteo},
  booktitle = {Proceedings of the 42nd International Conference on Machine Learning},
  series = {Proceedings of Machine Learning Research},
  volume = {267},
  pages = {18811--18830},
  year = {2025},
  url = {https://proceedings.mlr.press/v267/gardinazzi25a.html}
}

@inproceedings{yang2026_mmsi_bench,
  title = {{MMSI-Bench}: A Benchmark for Multi-Image Spatial Intelligence},
  author = {Yang, Sihan and Xu, Runsen and Xie, Yiman and Yang, Sizhe and Li, Mo and Lin, Jingli and Zhu, Chenming and Chen, Xiaochen and Duan, Haodong and Yue, Xiangyu and Lin, Dahua and Wang, Tai and Pang, Jiangmiao},
  booktitle = {International Conference on Learning Representations},
  year = {2026},
  eprint = {2505.23764},
  archivePrefix = {arXiv},
  url = {https://arxiv.org/abs/2505.23764}
}

@inproceedings{ma2025_3dsrbench,
  title = {{3DSRBench}: A Comprehensive 3D Spatial Reasoning Benchmark},
  author = {Ma, Wufei and Chen, Haoyu and Zhang, Guofeng and Chou, Yu-Cheng and Chen, Jieneng and de Melo, Celso M. and Yuille, Alan},
  booktitle = {Proceedings of the IEEE/CVF International Conference on Computer Vision},
  year = {2025},
  eprint = {2412.07825},
  archivePrefix = {arXiv},
  url = {https://arxiv.org/abs/2412.07825}
}

@inproceedings{jia2026_omnispatial,
  title = {{OmniSpatial}: Towards Comprehensive Spatial Reasoning Benchmark for Vision Language Models},
  author = {Jia, Mengdi and Qi, Zekun and Zhang, Shaochen and Zhang, Wenyao and Yu, Xinqiang and He, Jiawei and Wang, He and Yi, Li},
  booktitle = {International Conference on Learning Representations},
  year = {2026},
  eprint = {2506.03135},
  archivePrefix = {arXiv},
  url = {https://arxiv.org/abs/2506.03135}
}

@inproceedings{wang2020_est_vqa,
  title = {On the General Value of Evidence, and Bilingual Scene-Text Visual Question Answering},
  author = {Wang, Xinyu and Liu, Yuliang and Shen, Chunhua and Ng, Chun Chet and Luo, Canjie and Jin, Lianwen and Chan, Chee Seng and van den Hengel, Anton and Wang, Liangwei},
  booktitle = {Proceedings of the IEEE/CVF Conference on Computer Vision and Pattern Recognition},
  pages = {10126--10135},
  year = {2020},
  url = {https://openaccess.thecvf.com/content_CVPR_2020/html/Wang_On_the_General_Value_of_Evidence_and_Bilingual_Scene-Text_Visual_CVPR_2020_paper.html}
}
\clearpage

\appendix
\twocolumn[{%
    \centering
    \LARGE\bfseries Appendix\par
    \vspace{2.2em}
}]

This appendix provides additional details, analysis, and visualizations for SpatialStream:  
Section~\ref{app:localized_blocks} reports the VLM-side target structures and 3D-model-side geometry source layers selected by our internal structure analysis. 
Section~\ref{app:vsi_category} shows fine-grained results on VSI-Bench and comparisons on additional spatial reasoning benchmarks.
Section~\ref{app:more_ablation} presents extensive ablation studies on the fusion scheme, adapter dimension, semantic-structure exclusion, various selection and mapping strategies.
Section~\ref{llava} demonstrates the adaptability of SpatialStream to the LLaVA-OneVision architecture.
Section~\ref{cost} analyzes the computational cost and parameter overhead.
Section~\ref{app:topological_visualization} provides additional topological visualizations before and after spatial injection, together with the topological evidence used to adapt SpatialStream to $\pi^3$. 
Section~\ref{app:implementation} details the training recipe. 
Section~\ref{app:spatial_datasets} summarizes the evaluation benchmarks used in the paper.

\section{Localized Structures and Geometry Source Layers}
\label{app:localized_blocks}
\subsection{Localized Target Structures in VLMs}
SpatialStream localizes the spatially demand structures set $S_{\rm spa}$ in VLM using the gradient-informed structured importance metric in Eq.~(1) of the main paper. For localization, we use 100 semantic samples from EST-VQA~\cite{wang2020_est_vqa} and 100 spatial samples drawn from a combined dataset from CV-Bench~\cite{tong2024cambrian1}, SPBench~\cite{li2025_spatialladder}, SPAR-Bench~\cite{zhang2025_spar}, MindCube~\cite{yin2025_spatial_mental_modeling}, and VSI-Bench~\cite{yang2025_thinking_space}.
We perform fine-grained localization at the attention- and MLP-block level by first selecting the top 50\% highest-scoring blocks for spatial tasks and then excluding the top 25\% blocks associated with semantic tasks. This procedure yields $\sim$ top 25\% blocks that are specifically important for spatial processing, which are retained as the spatial-demand structures.
The complete sets identified for Qwen2.5-VL-3B and Qwen3.5-4B are provided in Table~\ref{tab:localized_blocks}. As shown in the left panels of Fig.~\ref{fig:qwen25_topology} and Fig.~\ref{fig:qwen35_topology}, these structures largely coincide with regions exhibiting low birth frequencies of long-lived topological components under spatial tasks, indicating unstable spatial processing.
Here, the curves with $\alpha>0$ correspond to long-lived topological components, and larger $\alpha$ values indicate longer lifetimes and greater topological stability.
Notably, the localized structures differ across VLMs, highlighting the model-specific nature of their internal spatial demands.

\subsection{Geometry Source Layers}
On the 3D foundation model side, we use topological persistence analysis to identify layers where stable, long-lived geometric structures are consistently born. The resulting geometric source layers $\Omega_{\rm geo}$ for VGGT and $\pi^3$ are listed in Table~\ref{tab:localized_layers}. Effective-rank analysis further verifies that these intermediate layers retain sufficient representational diversity. Details of the geometric source layers localization process for $\pi^3$ are provided in Section~\ref{sec:pi3}.

\begin{table}[t]
\centering
\resizebox{\linewidth}{!}{
\begin{tabular}{c|c}
\toprule
 & \textbf{Target VLMs Structures} \\
\midrule
\multirow{4}{*}{Qwen2.5-VL-3B}
& Self-attention blocks at layers \\
& $\{11,12,13,14,15,16,26,27\}$; \\
& MLP blocks at layers \\
& $\{11,12,13,14,15,16,17,18,19,24\}$. \\
\midrule
\multirow{4}{*}{Qwen3.5-4B}
& Linear-attention blocks at layers\\ 
& $\{8,9,12,13,16,17\}$; \\
& MLP blocks at layers \\
& $\{2,3,4,5,7,8,9,10,11,12,13,14,31\}$. \\
\bottomrule
\end{tabular}}
\caption{Localized VLM target structures used for SpatialStream injection in Qwen2.5-VL-3B and Qwen3.5-4B.}
\label{tab:localized_blocks}
\end{table}

\begin{table}[t]
\centering
\begin{tabular}{c|c}
\toprule
 & \textbf{Source Geometry Layers} \\
\midrule
VGGT
&  $\{8,9,10\ldots,17,23\}$ \\
\midrule
$\pi^3$
&  $\{18,19,20\ldots,27,34\}$ \\
\bottomrule
\end{tabular}
\caption{Selected geometry source layers in VGGT and $\pi^3$.}
\label{tab:localized_layers}
\end{table}

\begin{table*}[t]
\centering
\small
\setlength{\tabcolsep}{4pt}
\renewcommand{\arraystretch}{1.08}
\resizebox{0.98\linewidth}{!}{
\begin{tabular}{l|c|cccc|cccc}
\toprule
\multicolumn{1}{c|}{\multirow{2}{*}{\textbf{Methods}}}
& \multirow{2}{*}{\textbf{Avg.}}
& \multicolumn{4}{c|}{\cellcolor{orange!10}\textsc{Numerical Answer}}
& \multicolumn{4}{c}{\cellcolor{yellow!10}\textsc{Multiple-Choice Answer}} \\
\cmidrule(lr){3-6} \cmidrule(lr){7-10}
& 
& \textbf{Obj. Count}
& \textbf{Abs. Dist.}
& \textbf{Obj. Size}
& \textbf{Room Size}
& \textbf{Rel. Dist.}
& \textbf{Rel. Dir.}
& \textbf{Route Plan}
& \textbf{Appr. Order} \\
\midrule
\rowcolor{blue!5}
\multicolumn{10}{l}{\textit{\textbf{Baseline}}} \\
Qwen2.5-VL-3B
&28.7 & 33.1&  19.4&  17.4&  24.8&  37.3 & 44.3 & 31.4 & 22.0\\
Qwen3.5-4B
&53.6 &56.5& 36.5 &67.5 &53.8& 60.3 &57.5 &34.0 &62.3\\
\rowcolor{blue!5}
\multicolumn{10}{l}{\textit{\textbf{Proprietary Models (API)}}} \\
Human Level
&79.2& 94.3& 47.0 &60.4 &45.9& 94.7 &95.8& 95.8& 100.0\\
GPT-4o
&34.0 &46.2& 5.3& 43.8& 38.2& 37.0 &41.3 &31.5 &28.5\\
Gemini-2.5-Pro&53.5 &46.0 &37.3 &68.7 &54.3 &61.9 &43.9 &47.4 &68.7\\
\rowcolor{blue!5}
\multicolumn{10}{l}{\textit{\textbf{Open-source Models}}} \\
LLaVA-NeXT-Video-7B & 35.6 &48.5& 14.0 &47.8 &24.2 &43.5& 42.4 &34.0& 30.6\\
LLaVA-Onevision-7B
 & 32.4 &  47.7 &  20.2 &  47.4  & 12.3 &  42.5  & 35.2 &  29.4 &  24.4\\
InternVL3-8B
& 42.1 & 66.0&  34.8 & 43.6 & 47.5&  48.0 & 39.3 & 26.2&  31.3\\
Qwen2.5-VL-7B
&29.3 &25.2 &10.5 &36.4 &29.6 &38.4 &38.0 &29.8& 26.8\\
\midrule
\rowcolor{blue!5}
\multicolumn{10}{l}{\textit{\textbf{Spatial Intelligence Models}}} \\
SpaceQwen2.5-VL-3B
& 25.5 & 13.0 & 18.0 &12.0 & 23.6& 54.0 & 39.9 & 36.0 & 24.0 \\
SpatialLadder-3B
&45.7& 63.5& 34.3& 61.7 &43.9 &45.4& 44.8 &35.6 &36.4\\
VG-LLM-4B
&47.3 & 66.0 & 37.8 & 55.2 & 59.2 &44.6 & 45.6 & 33.5 & 36.4 \\
Spatial-MLLM-4B
&47.0 & 65.3 & 34.8 & 63.1 & 45.1 & 41.3 & 46.2 & 33.5 & 46.3 \\
SpaceR-7B
&45.5 &57.8 &28.2& 59.9& 47.1& 40.1& 45.4 &33.5 &52.1\\
VILASR-7B& 45.5& 63.5 &34.4& 60.6 &30.9 &48.9 &45.2& 30.4& 49.2 \\
SpatialStack-4B
& 58.7 & 69.9 & 41.4 & 62.1 & 59.3&  53.9 & 56.9 & 47.2 & \textbf{79.4}\\
SpatialStack-5B
&65.6 &70.9 & 52.5 & 67.8 & 62.7 & \textbf{65.9} & \textbf{82.5} & 44.9 & 77.7 \\
VLM-3R-7B
&60.9 &70.2 &49.4& \textbf{69.2} &67.1 &65.4& 80.5 &45.4 &40.1\\
3DRS-7B
&45.9& 68.7 &34.8& 53.6 &56.6 &40.9 &43.2 &30.4 &39.2\\
Cambrian-S-3B
&57.3 &70.7 &40.6 &68.0& 46.3 &64.8 &61.9& 27.3 &78.8 \\
GeoThinker Qwen2.5VL-3B
&48.9 &68.5 &36.1 &57.3 &62.5& 43.7& 47.9 &34.5 &40.9\\
\rowcolor{blue!5}
\multicolumn{10}{l}{\textit{\textbf{Ours}}} \\
\midrule
SpatialStream (Qwen2.5-3B)
&59.8 &69.9 & 43.8 & 64.8& 65.6 & 54.5 & 50.8 & 49.1 & 80.0 \\
SpatialStream (Qwen3.5-4B)
&\textbf{67.9} &\textbf{72.4} & \textbf{56.2}  &68.4 & \textbf{71.4}  &64.8  & 75.6  &\textbf{56.0}  &78.0 \\
\bottomrule
\end{tabular}
}
\caption{Category-level performance on VSI-Bench. The benchmark includes numerical-answer tasks and multiple-choice tasks covering metric, relational, route-planning, and temporal spatial reasoning.}
\label{tab:vsi_category}
\end{table*}

\section{Additional Spatial Reasoning Results}
\label{app:vsi_category}
\subsection{Category-Level Results on VSI-Bench}
VSI-Bench evaluates video spatial intelligence through both numerical-answer and multiple-choice tasks. The numerical subset measures object counting, absolute distance, object size, and room size estimation, while the multiple-choice subset measures relative distance, relative direction, route planning, and appearance order. Table~\ref{tab:vsi_category} presents the complete category-level results.
The improvement of SpatialStream are consistent across two base VLMs and across heterogeneous spatial task types.

\subsection{Evaluation on Additional Spatial Reasoning Benchmarks}
We further evaluate SpatialStream on three additional spatial reasoning benchmarks: MMSI-Bench~\cite{yang2026_mmsi_bench}, 3DSRBench~\cite{ma2025_3dsrbench}, and OmniSpatial~\cite{jia2026_omnispatial}. Since VGGT contains 1B parameters, we denote SpatialStream built on Qwen3.5-4B as SpatialStream-5B. As reported in Table~\ref{tab:moreSpatial}, SpatialStream-5B surpasses larger models such as VLM-3R-7B and GeoThinker-9B \cite{li2026_thinking_geometry_active} in average performance, demonstrating that the proposed structure-guided enhancement generalizes effectively across diverse spatial reasoning benchmarks.

\begin{table}[t]
\small
    \centering
    \begin{tabular}{l|cccc}
    \toprule
     \textbf{Model}
& \makecell{\textbf{MMSI-}\\ \textbf{Bench}}
& \makecell{\textbf{3DSR}\\ \textbf{Bench}}
& \makecell{\textbf{Omni-}\\ \textbf{Spatial}}
& \textbf{Avg.} \\
      \midrule
     SpatialLadder-3B
& 27.4 & 42.8 & \textbf{41.9} & 37.4 \\
Cambrain-S-3B
& 27.0 & 50.9 & \textbf{41.9} & 39.9 \\
Spatial-MLLM-4B
& 26.1 & 36.2 & 38.0 & 33.4 \\
VG-LLM-4B
& 27.6 &47.6 & 35.2 &36.8 \\
SpatialStack-5B
&29.5 & 51.0 & 39.6 & 40.0\\
ViLASR-7B
& 30.2 & 46.6 & 19.9 & 32.2 \\
VLM-3R-7B
& 27.9 & 51.5 & 43.3 & 40.9 \\
SpaceR-7B
& 27.4 & 40.5 & 41.0 & 36.3 \\
GeoThinker-9B
& 30.9 & \textbf{51.9} & 40.1 & 41.0 \\
SpatialStream-5B
& \textbf{31.2} &  51.6 & 41.0 & \textbf{41.3} \\
\bottomrule
\end{tabular}
\caption{Comparison on three additional spatial reasoning benchmarks.}
    \label{tab:moreSpatial}
\end{table}

\section{Additional Ablation Studies}
\label{app:more_ablation}
\subsection{Fusion Scheme}
Table ~\ref{tab:ablation_scheme} examines the effect of different fusion schemes. We compare additive fusion and cross-attention under two injection strategies: manually specified early-layer injection following \citet{zhang2026_spatialstack_layered_geometrylanguage} and our structure-guided injection into spatial-demand structures. The former maps VGGT layers 11, 17, and 23 to VLM layers 0, 1, and 2, respectively.

With early-layer injection strategy, replacing additive fusion with cross-attention reduces the average score to 63.26, below the finetuning baseline. This substantial variation indicates that manually selected injection positions are highly sensitive to the choice of fusion mechanism.
In contrast, both fusion schemes perform strongly when applied to the spatial-demand structures identified by our method. Additive fusion achieves an average score of 66.4, and cross-attention further improves it to 67.5, yielding the best overall performance. These results show that structure-guided localization provides robust injection positions across different fusion mechanisms. Moreover, cross-attention allows VLM patch tokens to selectively retrieve relevant geometric information, leading to stronger spatial reasoning performance.

\begin{table}[t]
\centering
\resizebox{\linewidth}{!}{%
\begin{tabular}{ll|ccccc|c}
\toprule
\textbf{Method}
& \textbf{Scheme}
& \makecell{\textbf{CV}\\\textbf{Bench}}
& \makecell{\textbf{SP}\\\textbf{Bench}}
& \makecell{\textbf{SPAR}\\\textbf{Bench}}
& \makecell{\textbf{Mind-}\\\textbf{Cube}}
& \makecell{\textbf{VSI}\\\textbf{Bench}}
& \textbf{Avg.} \\
\midrule

\rowcolor{gray!15}
\multicolumn{2}{c|}{Qwen3.5-4B (sft)}
& 84.5 & 63.2 & 69.6 & 42.3 & 63.6 & 64.6 \\

\midrule

\multirow{2}{*}{EarlyFusion}
& Add
& 84.7 & 64.7 & 71.1 & 41.4 & 65.6 & 65.5 \\

& Cross-Attn.
& 84.9 & 64.1 & 70.9 & 36.4 & 60.1 & 63.3 \\

\midrule

\multirow{2}{*}{SpatialStream}
& Add
& \textbf{85.6} & 64.2 & \textbf{74.0} & 42.3 & 65.8 & 66.4 \\

& Cross-Attn.
& 85.5 & \textbf{66.7} & 72.0 & \textbf{45.6}
& \textbf{67.9} & \textbf{67.5} \\

\bottomrule
\end{tabular}%
}
\caption{Fusion-scheme ablation under specified early-layer injection and our structure-guided injection into spatially deficient structures.}
\label{tab:ablation_scheme}
\end{table}

\begin{table}[t]
\centering
\small
\setlength{\tabcolsep}{3pt}
\renewcommand{\arraystretch}{1.05}
\resizebox{\linewidth}{!}{
\begin{tabular}{c|ccccc|c}
\toprule
\textbf{\makecell{Exclude\\Semantic Top-$K$}}
& \makecell{\textbf{CV}\\\textbf{Bench}}
& \makecell{\textbf{SP}\\\textbf{Bench}}
& \makecell{\textbf{SPAR}\\\textbf{Bench}}
& \makecell{\textbf{Mind-}\\\textbf{Cube}}
& \makecell{\textbf{VSI}\\\textbf{Bench}}
& \textbf{Avg.} \\
\midrule
$\times$
& 84.9 & 64.7 & 70.3 & \textbf{46.5} & 64.1 & 66.1 \\
$\checkmark$
& \textbf{85.5} & \textbf{66.7} & \textbf{72.0} & 45.6
& \textbf{67.9} & \textbf{67.5} \\
\bottomrule
\end{tabular}
}
\caption{Ablation on excluding semantic-important structures during
spatial-demand localization. }
\label{tab:ablation_semantic}
\end{table}

\begin{table}[t]
\centering
\small
\setlength{\tabcolsep}{3pt}
\renewcommand{\arraystretch}{1.05}

\begin{tabular}{c|ccccc|c}
\toprule
\textbf{Dimension $d_a$}
& \makecell{\textbf{CV}\\\textbf{Bench}}
& \makecell{\textbf{SP}\\\textbf{Bench}}
& \makecell{\textbf{SPAR}\\\textbf{Bench}}
&\makecell{\textbf{Mind-}\\\textbf{Cube}}
& \makecell{\textbf{VSI}\\\textbf{Bench}}
& \textbf{Avg.} \\
\midrule
256  & \textbf{85.9} & 62.5 & 71.4 & 42.3 & 64.2 & 65.3 \\
512  & 85.5 & \textbf{66.7} & \textbf{72.0} & \textbf{45.6} & \textbf{67.9} & \textbf{67.5} \\
1024 & 85.2 & 64.2 & 71.9 & 43.1 & 65.6 & 66.0 \\
\bottomrule
\end{tabular}
\caption{Ablation on the cross-attention adapter dimension $d_a$ across spatial reasoning benchmarks.}
\label{tab:ablation_cross_dim}
\end{table}

\subsection{Cross-Attention Adapter Dimension}
Table~\ref{tab:ablation_cross_dim} shows the effect of the adapter dimension $d_a$ in the cross-attention fusion modules. A dimension of 512 achieves the highest average accuracy, suggesting an effective balance between fusion capacity and representational efficiency. A smaller adapter may constrain the transfer of geometric information, whereas an excessively large adapter may introduce redundant features and increase optimization difficulty.

\subsection{Semantic-Structure Exclusion}
Table~\ref{tab:ablation_semantic} examines the effect of excluding
semantic-important structures during spatial-demand localization. To ensure a fair comparison, we keep the number of selected structures identical across the two settings. 
Without this exclusion, the selected structures may contain blocks that are
generally important for visual-semantic processing rather than specifically
required for spatial reasoning. Excluding the structures with the highest semantic importance scores improves the average score from 66.1 to 67.5. It demonstrates that separating
spatial demand from general semantic importance produces more spatial-specific
target structures and provides more effective guidance for geometric
integration.

\subsection{Target Block Selection Strategy}
We compare our gradient-based target selection with ranking VLM blocks by activation magnitude on spatial tasks. SpatialStream performs better across all five benchmarks (Table~\ref{tab:ss-target}), suggesting that spatial gradients help identify blocks that need spatial enhancement.

\begin{table}[t]
\centering
\small
\setlength{\tabcolsep}{3pt}
\renewcommand{\arraystretch}{1.05}

\begin{tabular}{c|ccccc|c}
\toprule
\textbf{Strategy}
& \makecell{\textbf{CV}\\\textbf{Bench}}
& \makecell{\textbf{SP}\\\textbf{Bench}}
& \makecell{\textbf{SPAR}\\\textbf{Bench}}
& \makecell{\textbf{Mind-}\\\textbf{Cube}}
& \makecell{\textbf{VSI}\\\textbf{Bench}}
& \textbf{Avg.} \\
\midrule
Activation & 84.8 & 63.0 & 70.5 & 44.2 & 65.8 & 65.7 \\
Gradient & \textbf{85.5} & \textbf{66.7} & \textbf{72.0} & \textbf{45.6} & \textbf{67.9} & \textbf{67.5} \\
\bottomrule
\end{tabular}
\caption{Gradient-based and activation-based selection strategy of target blocks in Qwen3.5-4B.}
\label{tab:ss-target}
\end{table}

\subsection{Source Layer Selection Strategy}
We compare topology-guided source selection with two alternatives: using solely the final VGGT layer (Fixed-G23) and uniformly sampling the same number of layers. Topology-guided selection yields the highest average score (Table~\ref{tab:ss-source}), demonstrating the value of using topological structure to identify suitable source layers, rather than merely relying on the number of layers.

\begin{table*}[t]
\centering
\small
\setlength{\tabcolsep}{3pt}
\renewcommand{\arraystretch}{1.05}
\begin{tabular}{c|ccccc|c}
\toprule
\textbf{Model}
& \makecell{\textbf{CV-Bench}}
& \makecell{\textbf{SPBench}}
& \makecell{\textbf{SPAR-Bench}}
& \makecell{\textbf{MindCube}}
& \makecell{\textbf{VSI-Bench}}
& \textbf{Avg.} \\
\midrule
LLaVA-OneVision-1.5-4B & 76.5 & 39.5 & 36.1 & 39.8 & 34.9 & 45.4 \\
EarlyFusion (LLaVA-OneVision-1.5-4B) & 77.5 & 58.8 & 64.9 & 37.9 & 49.6 & 57.7 \\
SpatialStream (LLaVA-OneVision-1.5-4B) & \textbf{77.7} & \textbf{59.2} & \textbf{65.5} & \textbf{40.4} & \textbf{50.0} & \textbf{58.6} \\
\bottomrule
\end{tabular}
\caption{Performance on LLaVA-OneVision-1.5-4B.}
\label{tab:ss-llava}
\end{table*}

\begin{table}[t]
\centering
\small
\setlength{\tabcolsep}{3pt}
\renewcommand{\arraystretch}{1.05}

\begin{tabular}{c|ccccc|c}
\toprule
\textbf{Strategy}
& \makecell{\textbf{CV}\\\textbf{Bench}}
& \makecell{\textbf{SP}\\\textbf{Bench}}
& \makecell{\textbf{SPAR}\\\textbf{Bench}}
& \makecell{\textbf{Mind-}\\\textbf{Cube}}
& \makecell{\textbf{VSI}\\\textbf{Bench}}
& \textbf{Avg.} \\
\midrule
Fixed-G23 & \textbf{85.8} & 65.7 & 70.3 & 42.8 & 66.1 & 66.1 \\
Uniform & 85.0 & 64.2 & 70.5 & 42.8 & 67.1 & 65.9 \\
Topology-guided & 85.5 & \textbf{66.7} & \textbf{72.0} & \textbf{45.6} & \textbf{67.9} & \textbf{67.5} \\
\bottomrule
\end{tabular}
\caption{Comparison on source layer selection strategies.}
\label{tab:ss-source}
\end{table}

\subsection{All Layer Fusion}
In Table~\ref{tab:ss-fusion}, we compare SpatialStream, which injects selected VGGT features into selected VLM blocks, with a variant that injects all VGGT layers into every VLM layer. Our selective fusion achieves a higher average score with fewer adapter parameters, indicating the importance of identifying the structural requirements of the VLM and the geometric features to be injected.

\begin{table}[t]
\centering
\small
\setlength{\tabcolsep}{3pt}
\renewcommand{\arraystretch}{1.05}

\begin{tabular}{c|ccccc|c}
\toprule
\textbf{Strategy}
& \makecell{\textbf{CV}\\\textbf{Bench}}
& \makecell{\textbf{SP}\\\textbf{Bench}}
& \makecell{\textbf{SPAR}\\\textbf{Bench}}
& \makecell{\textbf{Mind-}\\\textbf{Cube}}
& \makecell{\textbf{VSI}\\\textbf{Bench}}
& \textbf{Avg.} \\
\midrule
All blocks & \textbf{86.0} & 64.1 & 71.2 & 40.5 & 65.2 & 65.4 \\
Selected blocks & 85.5 & \textbf{66.7} & \textbf{72.0} & \textbf{45.6} & \textbf{67.9} & \textbf{67.5} \\
\bottomrule
\end{tabular}
\caption{Selective and all-block fusion in Qwen3.5-4B.}
\label{tab:ss-fusion}
\end{table}

\subsection{Mapping Order}
Table \ref{tab:ss-order} evaluates the impact of mapping order by keeping the selected source layers and target blocks fixed, but reversing their assignment order. Our depth-ordered mapping yields superior performance, demonstrating that preserving the relative depth alignment is crucial for effective feature fusion.

\begin{table}[t]
\centering
\small
\setlength{\tabcolsep}{3pt}
\renewcommand{\arraystretch}{1.05}

\begin{tabular}{c|ccccc|c}
\toprule
\textbf{Order}
& \makecell{\textbf{CV}\\\textbf{Bench}}
& \makecell{\textbf{SP}\\\textbf{Bench}}
& \makecell{\textbf{SPAR}\\\textbf{Bench}}
& \makecell{\textbf{Mind-}\\\textbf{Cube}}
& \makecell{\textbf{VSI}\\\textbf{Bench}}
& \textbf{Avg.} \\
\midrule
Reversed & 84.9 & 63.1 & 69.3 & 43.5 & 62.1 & 64.6 \\
Depth-ordered & \textbf{85.5} & \textbf{66.7} & \textbf{72.0} & \textbf{45.6} & \textbf{67.9} & \textbf{67.5} \\
\bottomrule
\end{tabular}
\caption{Depth-ordered and reversed mappings of the same VGGT layers to the same VLM blocks.}
\label{tab:ss-order}
\end{table}

\subsection{VLM Block Selection Ratio}
Table~\ref{tab:ss-ratio} compares different top-$k$ fractions used for selecting spatially deficient blocks. The default ratio of 25\% achieves the highest average score, outperforming both larger and smaller proportions.

\begin{table}[t]
\centering
\small
\setlength{\tabcolsep}{3pt}
\renewcommand{\arraystretch}{1.05}

\begin{tabular}{c|ccccc|c}
\toprule
\textbf{Ratio}
& \makecell{\textbf{CV}\\\textbf{Bench}}
& \makecell{\textbf{SP}\\\textbf{Bench}}
& \makecell{\textbf{SPAR}\\\textbf{Bench}}
& \makecell{\textbf{Mind-}\\\textbf{Cube}}
& \makecell{\textbf{VSI}\\\textbf{Bench}}
& \textbf{Avg.} \\
\midrule
20\% & 85.1 & 66.0 & 69.3 & 44.3 & 69.9 & 66.9 \\
25\% & 85.5 & \textbf{66.7} & \textbf{72.0} & \textbf{45.6} & 67.9 & \textbf{67.5} \\
30\% & \textbf{85.9} & 65.6 & 70.2 & 39.4 & \textbf{70.7} & 66.4 \\
\bottomrule
\end{tabular}
\caption{Effect of the top-$k$ selection ratio. }
\label{tab:ss-ratio}
\end{table}

\begin{table}[t]
\centering
\small
\setlength{\tabcolsep}{3pt}
\renewcommand{\arraystretch}{1.05}

\begin{tabular}{c|ccc}
\toprule
\textbf{Metric}
& \textbf{Baseline}
& \textbf{+VGGT}
& \textbf{SpatialStream} \\
\midrule
Parameters (B) & 4.54 & 5.45 & 5.55 \\
FLOPs (T) & 6.29 & 10.42 & 10.64 \\
Latency (s) & 4.25 & 4.36 & 4.40 \\
Peak memory (GiB) & 8.63 & 12.28 & 12.50 \\
\bottomrule
\end{tabular}
\caption{Computational cost of Qwen3.5-4B alone, with VGGT, and with both VGGT and the SpatialStream adapters. Each configuration processes one $672\times672$ image and generates 128 tokens on a single NVIDIA A100 80\,GB GPU.}
\label{tab:ss-cost}
\end{table}

\begin{figure}[t]
    \centering

    \begin{minipage}{0.49\linewidth}
        \centering
        \includegraphics[width=\linewidth]{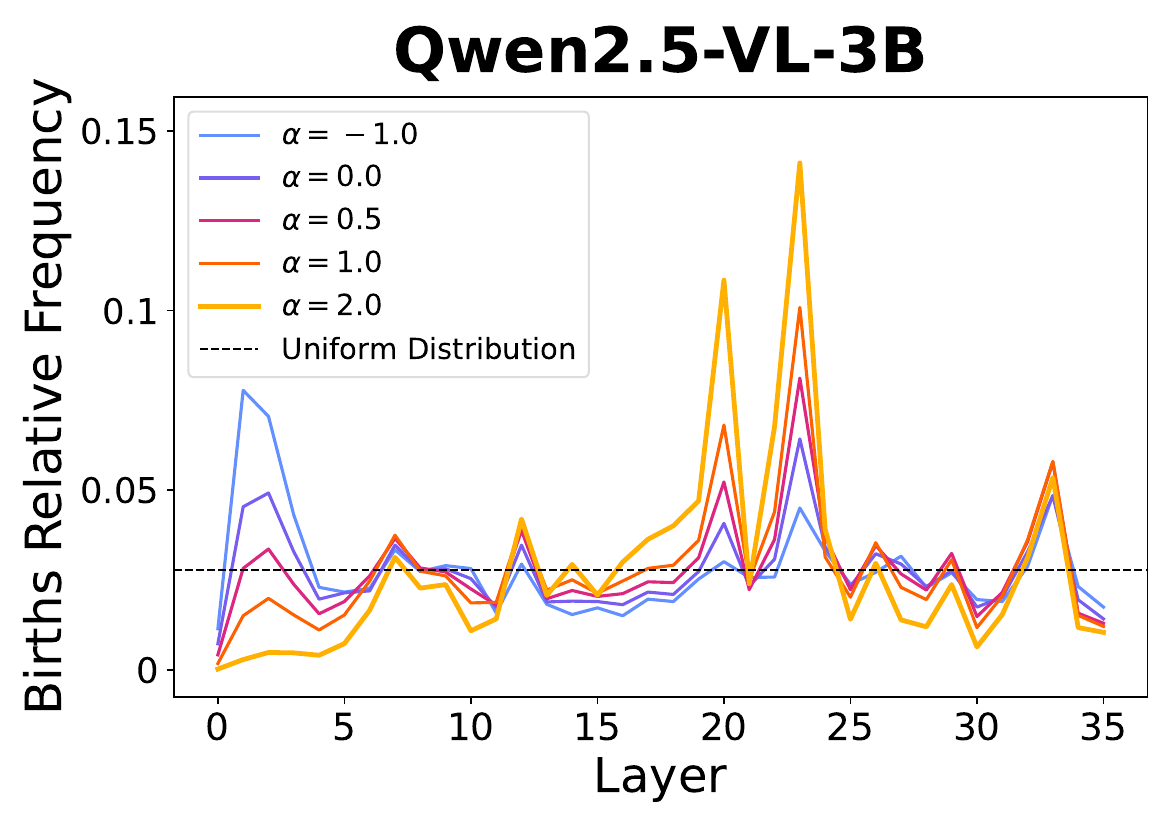}
    \end{minipage}
    \hfill
    \begin{minipage}{0.49\linewidth}
        \centering
        \includegraphics[width=\linewidth]{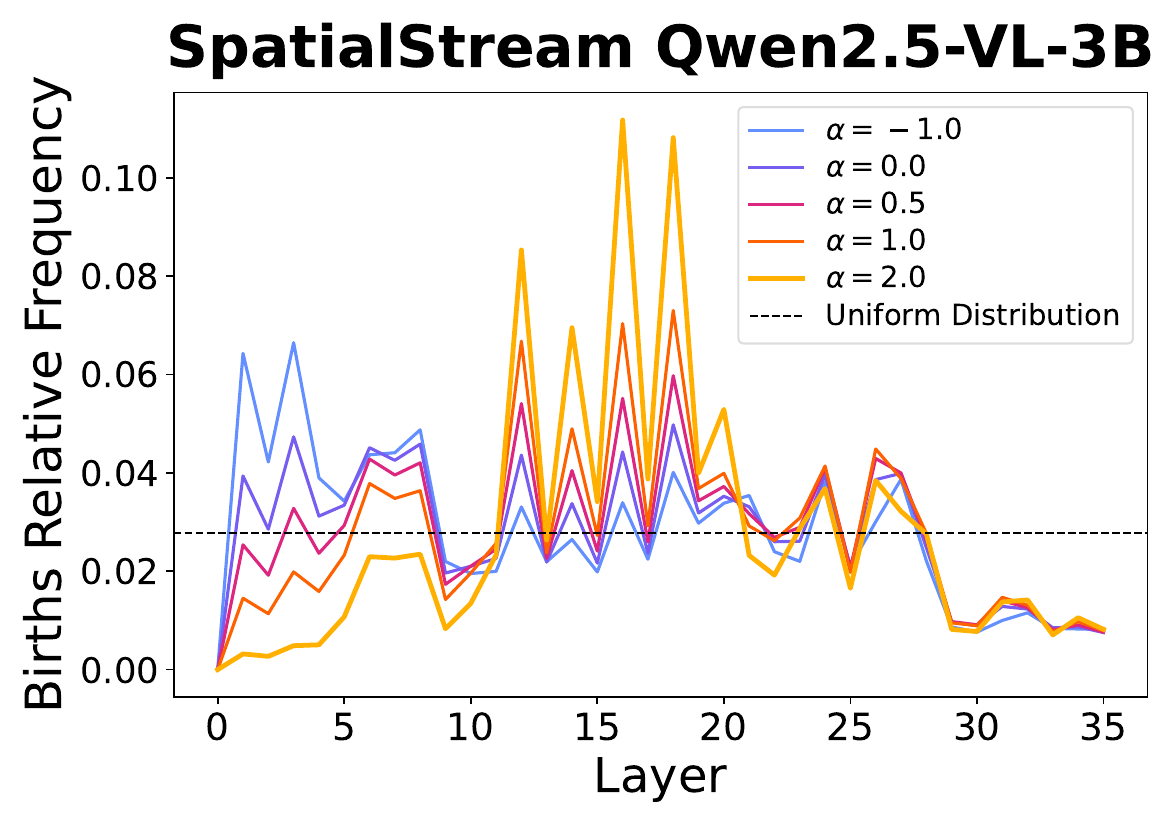}
    \end{minipage}
   \caption{Topological persistence on spatial tasks for Qwen2.5-VL-3B before (left) and after (right) SpatialStream injection. SpatialStream increases long-lived topological births in intermediate layers.}
    \label{fig:qwen25_topology}
\end{figure}

\begin{figure}[!t]
    \centering

    \begin{minipage}{0.49\linewidth}
        \centering
        \includegraphics[width=\linewidth]{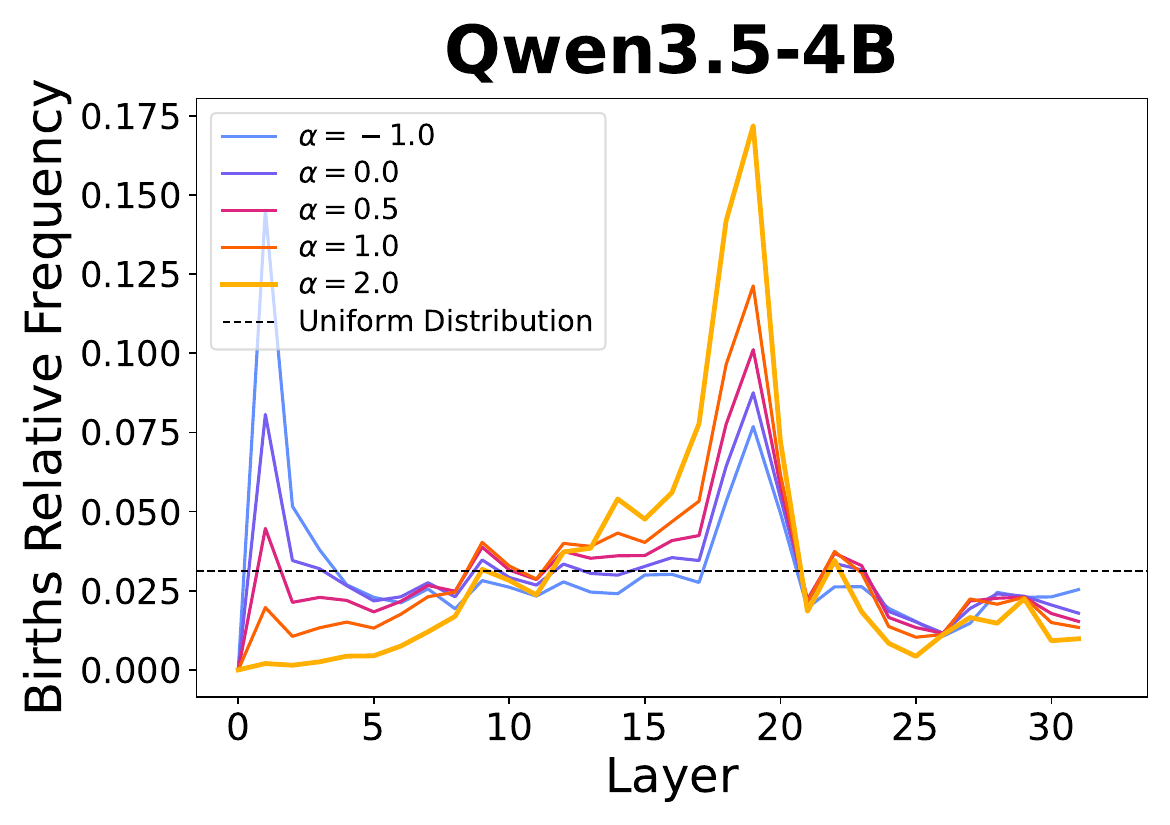}
    \end{minipage}
    \hfill
    \begin{minipage}{0.49\linewidth}
        \centering
        \includegraphics[width=\linewidth]{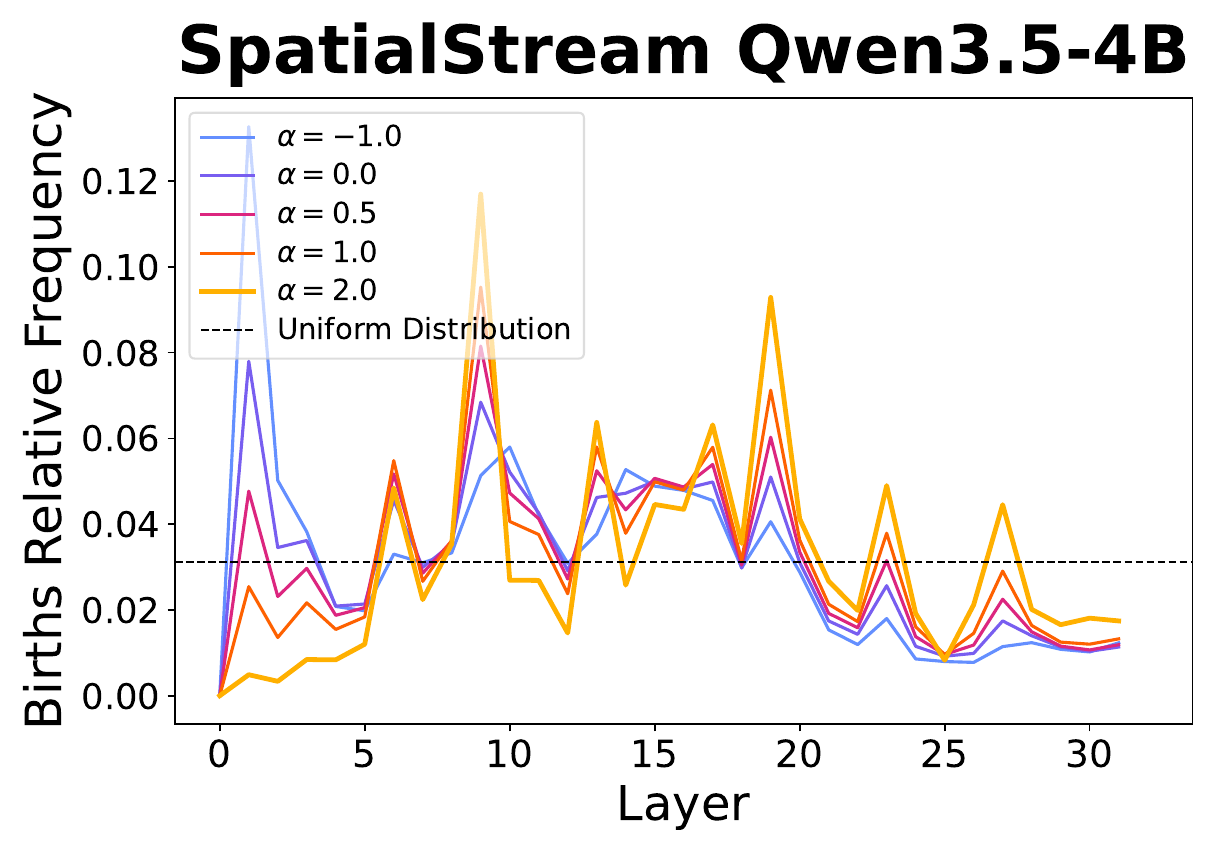}
    \end{minipage}

    \caption{Topological persistence on spatial tasks for Qwen3.5-4B before (left) and after (right) SpatialStream injection. SpatialStream yields a more continuous distribution of long-lived topological births across depth.}
    \label{fig:qwen35_topology}
\end{figure}

\begin{figure}[t]
    \centering

    \begin{minipage}{0.48\linewidth}
        \centering
        \includegraphics[width=\linewidth]{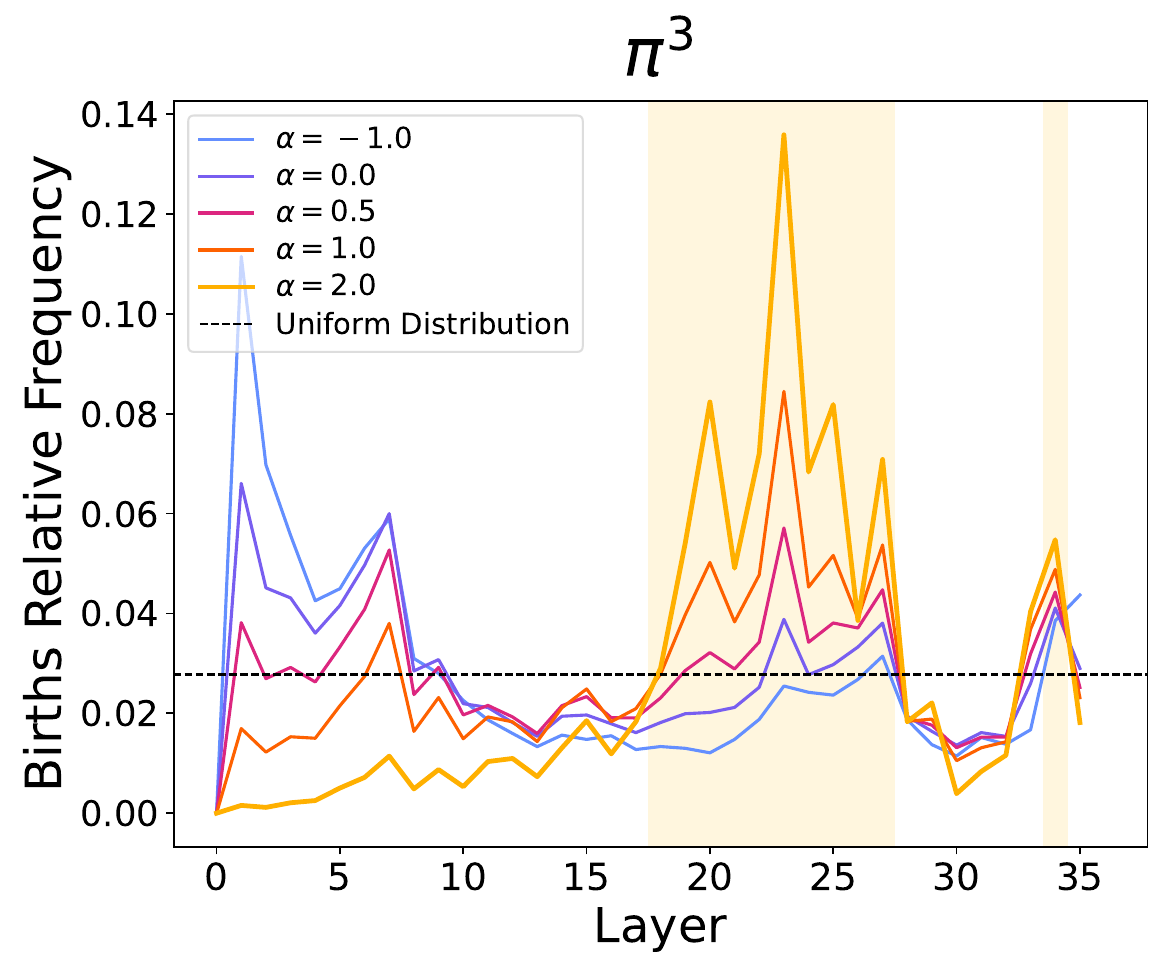}
    \end{minipage}
    \hfill
    \begin{minipage}{0.48\linewidth}
        \centering
        \includegraphics[width=\linewidth]{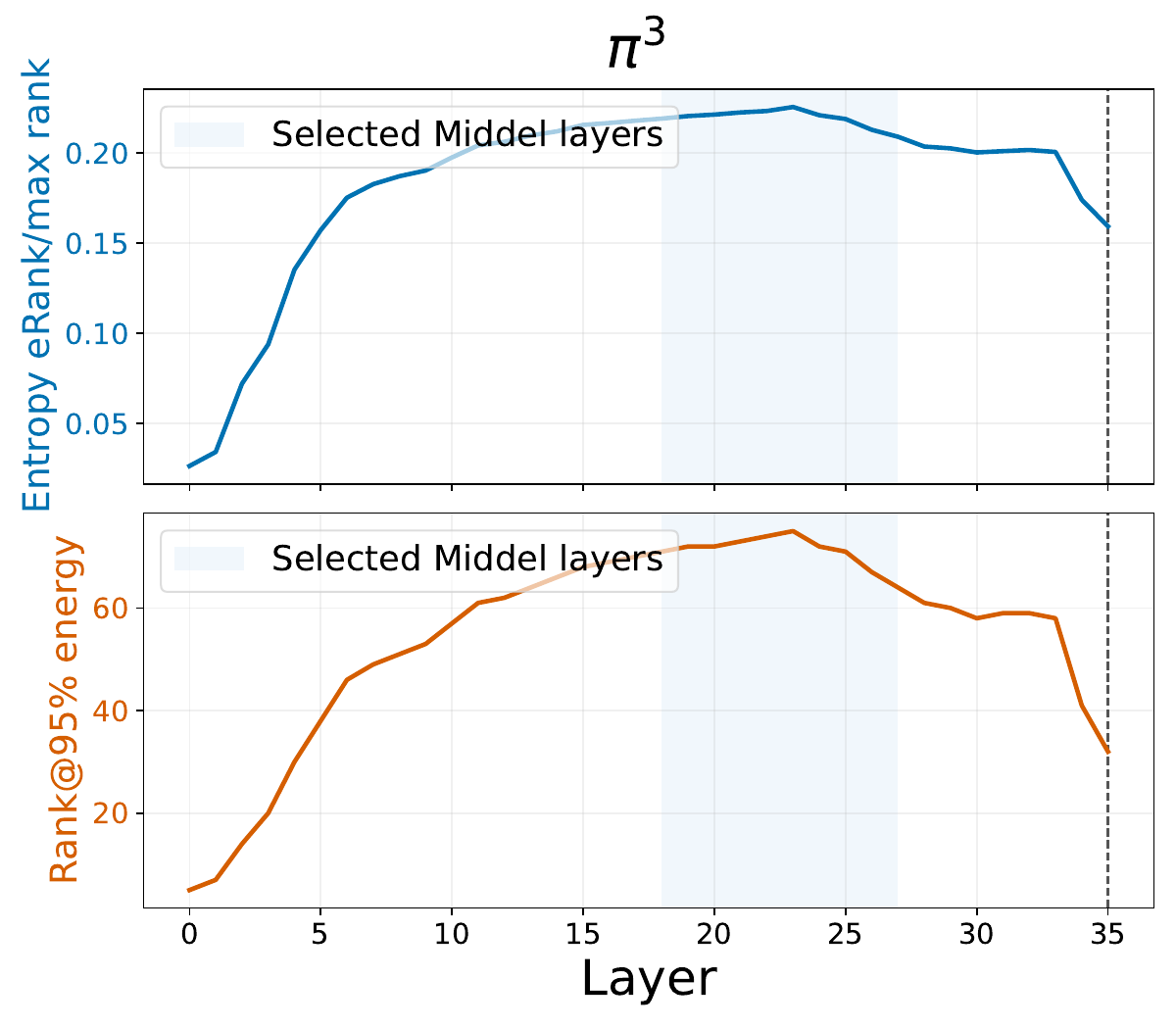}
    \end{minipage}

    \caption{Topological persistence (left) and effective-rank profile (right) of $\pi^3$. Layers 18--27 and 34 are selected as geometry source layers for SpatialStream.}
    \label{fig:pi3}
\end{figure}

\begin{table}[t]
\centering
\small
\setlength{\tabcolsep}{5pt}
\renewcommand{\arraystretch}{1.08}
\resizebox{\linewidth}{!}{
\begin{tabular}{l|c}
\toprule
\textbf{Item} & \textbf{Setting} \\
\midrule
Base VLMs&  Qwen2.5-VL-3B and Qwen3.5-4B \\
3D Foundation Model& VGGT-1B (frozen) and $\pi^3$-1B (frozen)\\
Trainable Modules
& \makecell{Cross-attention fusion modules\\and LLM decoder} \\
Training Epochs & 1 \\
Global batch size & 64 \\
Max Frame&8\\
Hardware & 4 NVIDIA A100 GPUs (80G)\\
Optimizer & AdamW \\
Weight decay & 0.1 \\
Scheduler & Warmup and cosine decay \\
Warmup ratio & 0.03 \\
Adapter dimension & $d_a=512$ \\
\bottomrule
\end{tabular}}
\caption{Implementation configuration for training.}
\label{tab:implementation_details}
\end{table}

\section{Adaptation to LLaVA-OneVision-1.5-4B}
\label{llava}
We train SpatialStream on LLaVA-OneVision-1.5-4B using 100K samples and compare it with both the base VLM and an EarlyFusion baseline. EarlyFusion maps VGGT layers 11, 17, and 23 to VLM blocks 0, 1, and 2, respectively. As shown in Table~\ref{tab:ss-llava}, SpatialStream outperforms both baselines across all five benchmarks, demonstrating its strong adaptability to different model architectures.

\section{Computational Cost}
\label{cost}
Table~\ref{tab:ss-cost} disentangles the computational costs of the VGGT backbone and our fusion adapters. While the VGGT integration increases the overall parameter count to 5.45B and computation to 10.42 TFLOPs, our proposed adapters are highly efficient. Specifically, SpatialStream introduces a minor adapter overhead of 105M parameters (1.9\%), 0.22 TFLOPs, and 0.22 GiB of peak memory. With these adapters contributing only 0.04,s to the overall 4.40,s end-to-end latency, this underscores the practical efficiency of our spatial injection design.

\section{Additional Topological Visualizations}
\label{app:topological_visualization} 

\subsection{Topological Comparison Before and After Injection}
We analyze the changes in the internal spatial processing of the base VLMs after targeted geometric integration. Under identical spatial reasoning inputs, the topological profiles of the original Qwen2.5-VL-3B and Qwen3.5-4B models are compared with those of their corresponding SpatialStream variants.
Figures~\ref{fig:qwen25_topology} and \ref{fig:qwen35_topology} show that the original models exhibit relatively sparse and delayed births of long-lived structures on spatial tasks. After geometric representations are integrated into the localized deficient substructures, the birth frequency of long-lived components increases in the intermediate regions, while their distribution becomes more continuous across depth. These changes indicate that SpatialStream establishes a more stable and sustained internal pathway for spatial processing.

\subsection{Topology and Effective-Rank Analysis of $\pi^3$}
\label{sec:pi3}
The left panel of Figure~\ref{fig:pi3} visualizes the topological persistence profiles of $\pi^3$. Long-lived topological structures are predominantly born in layers 18--27 and 34, which are used as source geometry layers when adapting SpatialStream to $\pi^3$. As shown in the right panel, layers 18--27 also exhibit high effective rank, indicating that these intermediate representations retain sufficient representational diversity.

\section{Implementation Details}
\label{app:implementation}
Both VGGT and $\pi^3$ contain approximately 1B parameters. Accordingly, SpatialStream instantiated with Qwen2.5-VL-3B and Qwen3.5-4B contains approximately 4B and 5B parameters, respectively. The 3D foundation model is kept frozen and serves only as the source of geometric representations, while the cross-attention fusion modules and the LLM decoder remain trainable. We train SpatialStream for one epoch with batch size of 64 on 4 NVIDIA A100 GPUs. Detailed configurations are provided in Table~\ref{tab:implementation_details}.

\section{Benchmark Descriptions}
\label{app:spatial_datasets}
\noindent \textbf{CV-Bench}~\cite{tong2024cambrian1} evaluates image-based 2D and 3D spatial questions, including spatial relations, object counting, depth ordering, and relative distance.

\noindent \textbf{SPBench}~\cite{li2025_spatialladder} contains single-image and multi-view QA for absolute distance, object size, relative distance, and relative direction.

\noindent \textbf{SPAR-Bench}~\cite{zhang2025_spar} is a 3D spatial benchmark covering single-view, multi-view, and video settings, with tasks on depth, distance, viewpoint, and object relations.

\noindent \textbf{MindCube}~\cite{yin2025_spatial_mental_modeling} evaluates spatial mental modeling from limited-view multi-image observations, requiring implicit scene maps and rotation-aware reasoning.

\noindent \textbf{VSI-Bench}~\cite{yang2025_thinking_space} evaluates video spatial intelligence through numerical and multiple-choice questions on metric estimation, relational reasoning, route planning, and appearance order.

\noindent \textbf{What'sUp}~\cite{kamath2023whatsup} evaluates basic prepositional spatial relations, such as left/right and above/below, in single images.

\noindent \textbf{EmbSpatial}~\cite{du2024_embspatial_bench} targets egocentric spatial understanding in embodied scenes, emphasizing action-relevant spatial relations for navigation-oriented reasoning.

\noindent \textbf{MMSI-Bench}~\cite{yang2026_mmsi_bench} tests  multi-image spatial intelligence with human-designed questions on camera, object, and region relations, as well as multi-step spatial reasoning.

\noindent \textbf{3DSRBench}~\cite{ma2025_3dsrbench} tests 3D spatial reasoning over natural images and synthetic multi-view scenes, covering height, location, orientation, and multi-object reasoning.

\noindent \textbf{OmniSpatial}~\cite{jia2026_omnispatial} provides a broad VLM spatial reasoning benchmark covering dynamic reasoning, spatial interaction, complex spatial logic, and perspective taking.

\noindent \textbf{ScienceQA}~\cite{lu2022_scienceqa} evaluates multimodal science question answering, requiring models to combine visual inputs with scientific knowledge and reasoning.

\noindent \textbf{MathVista}~\cite{lu2024_mathvista} evaluates visual mathematical reasoning over diagrams, charts, tables, geometry, and measurement problems.

\noindent \textbf{MME}~\cite{fu2025_mme} is a broad MLLM evaluation suite covering perception and cognition abilities, including recognition, OCR, counting, position perception, and reasoning.

\noindent \textbf{BLINK}~\cite{fu2024_blink} evaluates fine-grained visual perception, including spatial configuration, visual correspondence, counting, and relative attributes.

\noindent \textbf{Video-MME}~\cite{fu2025_video_mme} evaluates video understanding across different durations and domains, testing temporal perception, event understanding, and multimodal reasoning.



\end{document}